\documentclass{article}

\PassOptionsToPackage{numbers, compress}{natbib}

\usepackage[main,final]{neurips_2026}

\usepackage[utf8]{inputenc} %
\usepackage[T1]{fontenc}    %
\usepackage{url}            %
\usepackage{booktabs}       %
\usepackage{amsfonts}       %
\usepackage{nicefrac}       %
\usepackage{microtype}      %
\usepackage{xcolor}         %

\usepackage{graphicx}       %
\usepackage{amsmath}        %
\usepackage{amssymb}        %
\usepackage{enumitem}       %
\usepackage{multirow}
\usepackage{array}
\usepackage{colortbl}
\usepackage[skins,breakable,listings]{tcolorbox}

\usepackage{algorithm}
\usepackage{algpseudocode}

\usepackage{wrapfig}
\usepackage{needspace}
\usepackage{pifont}
\usepackage{hyperref}       %

\setlist[itemize]{topsep=2pt,itemsep=1pt,leftmargin=*}

\definecolor{gainblue}{RGB}{0,90,160}
\definecolor{lossred}{RGB}{180,0,0}

\definecolor{myblue}{RGB}{210,228,250}
\definecolor{myred}{RGB}{252,218,218}

\definecolor{DarkGreen}{rgb}{0.0, 0.45, 0.0}
\definecolor{PromptBg}{RGB}{253,252,248}
\definecolor{PromptRule}{RGB}{213,207,196}
\definecolor{PromptAccent}{RGB}{178,132,66}
\definecolor{PromptTitleBg}{RGB}{31,50,68}
\definecolor{PromptTitleText}{RGB}{252,249,241}
\definecolor{PromptTableHead}{RGB}{235,230,221}

\newtcblisting{promptcard}[1]{
  enhanced,
  breakable,
  listing only,
  colback=PromptBg,
  colframe=PromptRule,
  colbacktitle=PromptTitleBg,
  coltitle=PromptTitleText,
  boxrule=0.28pt,
  borderline west={1.1pt}{0pt}{PromptAccent},
  arc=1.5pt,
  outer arc=1.5pt,
  left=1.6mm,
  right=1.4mm,
  top=1.1mm,
  bottom=1.1mm,
  before skip=5pt,
  after skip=7pt,
  title={#1},
  fonttitle=\bfseries\small,
  titlerule=0pt,
  toptitle=0.55mm,
  bottomtitle=0.55mm,
  lefttitle=1.4mm,
  righttitle=1.4mm,
  listing options={
    basicstyle=\ttfamily\fontsize{8pt}{9pt}\selectfont,
    columns=fullflexible,
    keepspaces=true,
    breaklines=true,
    breakatwhitespace=false,
    showstringspaces=false
  }
}

\title{From Finding to Linking: Benchmarking and Advancing Cross-Long-Video Reasoning for Multimodal LLMs}

\hypersetup{
  hidelinks,
  pdftitle={From Finding to Linking: Benchmarking and Advancing Cross-Long-Video Reasoning for Multimodal LLMs},
  pdfauthor={Meng Luo, Zikang Zhou, Shanqing Xu, Shize Zhang, Bobo Li, Hao Fei, Mong-Li Lee, Wynne Hsu}
}

\author{%
  Meng Luo$^{1}$ \quad Zikang Zhou$^{1}$ \quad
  Shanqing Xu$^{1}$ \quad Shize Zhang$^{1}$ \\
  \textbf{Bobo Li}$^{1}$\thanks{Corresponding author: \texttt{libobo@nus.edu.sg}.} \quad \textbf{Hao Fei}$^{2}$ \quad
  \textbf{Mong-Li Lee}$^{1}$ \quad \textbf{Wynne Hsu}$^{1}$ \\
  $^{1}$National University of Singapore \quad $^{2}$University of Oxford
}

\begin{document}

\maketitle

\begin{abstract}
Reasoning across multiple long-form videos requires models to \emph{find}
sparse evidence within each video and \emph{link} related entities, events,
and narratives across streams. Existing long-video benchmarks mainly
evaluate single-video understanding, while multi-video benchmarks typically
use short clips. We introduce \textbf{CLoVR-Bench}, a comprehensive benchmark
for Cross-Long-Video Reasoning with 2{,}000 expert-annotated QA pairs over
400 long-form videos. Its three-level taxonomy covers Comparative Analysis,
Tracking and Retrieval, and Integrated Reasoning, spanning 14 tasks and 36
subtasks that diagnose both intra-video localization and inter-video
alignment. Our evaluation of 13 representative MLLMs shows substantial gaps
across this hierarchy, with performance degrading from localized comparison
to long-range retrieval and integrated cross-video reasoning. We further
propose \textbf{HOLMES}, a training-free framework that formulates
cross-long-video reasoning as evidence-slot filling over a typed binding
graph. HOLMES plans option-discriminating evidence slots, localizes
evidence with risk-conditioned policies, records coverage certificates for
failed searches, verifies cross-video bindings visually, audits constraints,
and returns answers through hard graph-readout gates. Experiments show that
HOLMES improves both open-source and closed-source backbones, outperforms
adapted long-video baselines, and yields the largest gains on tasks requiring
long-range evidence search and cross-video binding. Together, CLoVR-Bench
and HOLMES provide a diagnostic testbed and an interpretable baseline for
future cross-long-video reasoning.
\end{abstract}

\section{Introduction}
\label{sec:intro}

Real-world video understanding rarely comes as a single short clip.
Evidence is often scattered across long videos captured from different
cameras, viewpoints, or episodes, and an answer is reliable only when
the relevant moments are first found and then connected across streams \citep{wu2021towards, wu2026reading}.
Applications such as video archive review and egocentric-memory synthesis
therefore require more than isolated video comprehension: models must
reason over entities, events, and narratives distributed across multiple
long-form videos \citep{song2024moviechat, shu2025video, luo2026ai}. We study this setting as \emph{cross-long-video
reasoning}.

Cross-long-video reasoning poses two coupled challenges. First,
\emph{evidence finding} is difficult because each source video may last
tens of minutes, while the decisive evidence can occupy only a few
seconds. Uniform sampling and similarity retrieval \citep{liang2024keyvideollm, sun2025mdp3, hu2025m} can easily miss
visually subtle or temporally sparse events. Second, \emph{evidence
linking} is difficult because relevant people, objects, places, and
narratives may recur across videos under different viewpoints, temporal
orders, and appearances. Reliable reasoning therefore requires models not
only to locate sparse evidence within each long video, but also to verify
how pieces of evidence correspond across videos.

\begin{figure}[!t]
    \centering
    \includegraphics[width=1.0\linewidth]{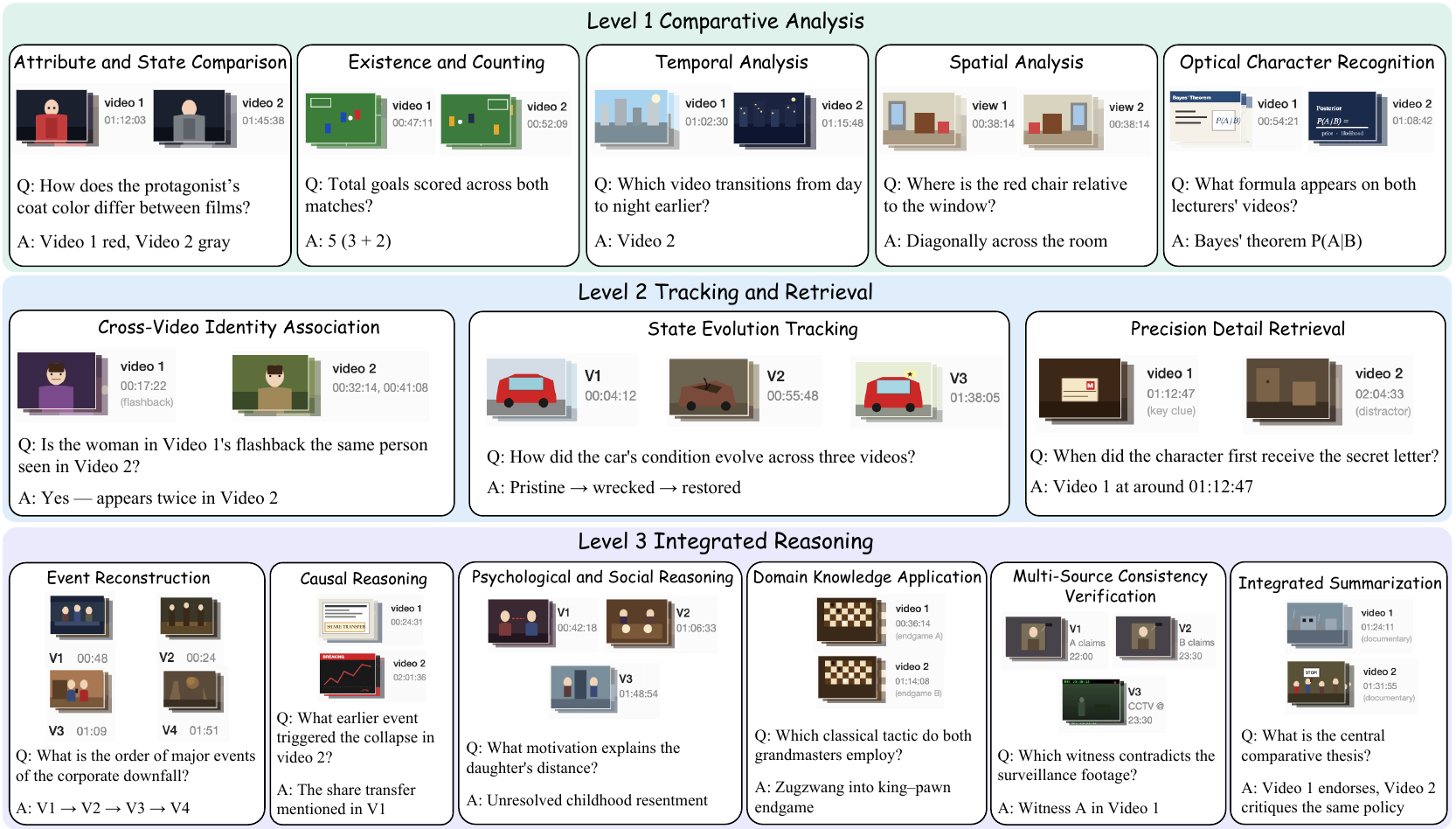}
        \vspace{-4mm}
    \caption{Overview of CLoVR-Bench. It evaluates cross-long-video reasoning
    across three hierarchical levels and 14 distinct tasks.}
    \label{fig:teaser}
\end{figure}

Existing benchmarks cover only adjacent parts of this regime. Long-video
benchmarks \citep{wu2024longvideobench, zhou2025mlvu} stress temporal context, but primarily evaluate one video at a
time. Multi-video benchmarks \citep{peng2025mvu, li2026crossvid} require cross-video comparison, but typically
use short clips in which relevant evidence is dense and easy to expose.
As a result, existing evaluations provide limited coverage of the joint
regime required for realistic cross-long-video reasoning: finding sparse
evidence in long streams and linking it across videos. To fill this gap,
we introduce \textbf{CLoVR-Bench}, a comprehensive benchmark for
\textbf{C}ross-\textbf{Lo}ng-\textbf{V}ideo \textbf{R}easoning with
2{,}000 expert-annotated QA pairs grounded in 400 real long-form videos,
each at least 30 minutes long. CLoVR-Bench organizes questions into a
three-level taxonomy: Comparative Analysis, Tracking and Retrieval, and
Integrated Reasoning (Figure~\ref{fig:teaser}). These levels span 14 tasks and 36
subtasks annotated with temporal evidence intervals and cross-video
links.

Our evaluation of 13 representative MLLMs reveals substantial gaps across
this hierarchy. Accuracy drops from localized comparative analysis to
tracking and retrieval, and further to integrated cross-video reasoning.
The largest gaps between models and humans occur on Integrated Reasoning
subtasks that require psychological and social reasoning, event
reconstruction, and cross-video consistency checking.
These results suggest that cross-long-video reasoning is not merely a
long-context scaling problem. Models need mechanisms that can selectively
search for sparse evidence, preserve uncertainty when evidence is not
found, and explicitly verify bindings across videos.

To this end, we propose \textbf{HOLMES}
(\textbf{H}ypothesis-driven \textbf{O}bservation, \textbf{L}inking, and
\textbf{M}ulti-source \textbf{E}vidence \textbf{S}ynthesis), a
training-free framework for structured evidence acquisition and visual
binding. Instead of prompting an MLLM to answer from a large
visual context, HOLMES builds an auditable evidence dossier: what evidence
must be found, where it was found, how evidence across videos is linked,
and whether the resulting graph satisfies the answer constraints. HOLMES
plans evidence slots that discriminate among candidate answers without
committing to one, localizes each slot with a risk-conditioned policy,
records coverage certificates for failed searches, verifies cross-video
bindings visually, audits constraints, and returns answers through hard
graph-readout gates.

Experiments show that HOLMES consistently improves both open-source and
closed-source MLLM backbones on CLoVR-Bench. The improvements are most
pronounced on tasks that require long-range evidence search and cross-video
binding, suggesting that performance depends not only on visual perception,
but also on how evidence is found, linked, and verified. Comparisons with
adapted long-video baselines further show that the proposed inference
structure transfers across backbones and to public long-video benchmarks.

In summary, our main contributions are:
\begin{itemize}
    \item We introduce \textbf{CLoVR-Bench}, a comprehensive benchmark for
    Cross-Long-Video Reasoning featuring 2{,}000 expert-annotated QA pairs
    over 400 real long-form videos, each at least 30 minutes long. It
    combines a hierarchical cognitive taxonomy with evidence-grounded
    annotations, including temporal evidence intervals and cross-video links.

    \item We systematically evaluate 13 MLLMs and adapted long-video
    baselines, revealing substantial performance gaps as tasks progress from
    perception-oriented comparison to long-range retrieval and integrated
    cross-video reasoning.

    \item We propose \textbf{HOLMES}, a training-free framework that turns
    cross-long-video QA from monolithic prompting into evidence-slot planning,
    risk-conditioned localization, typed visual binding, and hard-gated graph
    readout over an auditable evidence dossier.
\end{itemize}

\section{Related Work}

\textbf{Video MLLMs.}
Video MLLMs extend language-model reasoning to videos by coupling visual
encoders with language backbones and designing mechanisms for temporal
aggregation \citep{wu2023multimodal, tang2025video, luo2026evaluation}. As video duration increases, models must balance frame
sampling density, visual-token compression, temporal encoding, and
attention or memory efficiency. Recent systems improve long-video
processing through dynamic resolution, temporal position modeling,
visual-token reduction, and long-context language backbones. For example,
Qwen2.5-VL \citep{bai2025qwen25vltechnicalreport} introduces
dynamic-resolution processing and absolute time encoding for hour-scale
video comprehension with fine-grained event localization. Despite this
progress, current MLLMs remain brittle when evidence is sparse,
temporally distant, and distributed across multiple long videos, where
robust cross-video integration is required.

\textbf{Video Understanding Benchmarks.}
Existing benchmarks for video understanding and video QA largely follow a
single-video paradigm~\citep{luo2026dr}. Early efforts such as MVBench \citep{li2024mvbench}
cover diverse temporal reasoning skills with short clips, while recent
long-form benchmarks scale the temporal horizon to minutes or hours.
LongVideoBench \citep{wu2024longvideobench} introduces referring
reasoning over interleaved video-language inputs, and
MLVU \citep{zhou2025mlvu} targets multi-task evaluation across diverse
long-video genres. However, these long-video benchmarks still operate
primarily on single-video inputs and therefore do not test cross-video
evidence aggregation, comparison, and alignment. In parallel, multi-video
benchmarks have begun to evaluate reasoning across videos.
MVU-Eval \citep{peng2025mvu}, CVBench \citep{zhu2026cvbench}, and CrossVid \citep{li2026crossvid} expand
multi-video understanding, but their videos are much shorter than
hour-scale long-form footage, leaving sparse-evidence cross-video
reasoning underexplored. CLoVR-Bench complements these efforts by jointly
targeting multiple videos and long-form temporal contexts, emphasizing
evidence selection under noise, cross-video temporal alignment, and
integrative reasoning over sparse information distributed across extended
streams. Table~\ref{tab:benchmark_comparison} summarizes the key
differences. CVBench and CrossVid also use hierarchical task organization;
CLoVR-Bench specifically separates localized perception, long-range evidence
finding, and cross-video integration, with evidence annotations that support
the diagnostics in Appendix~\ref{app:sampling}.

\textbf{Long Video Understanding and Reasoning.}
A growing line of work improves long video QA at inference time through
uniform or adaptive sampling, keyframe selection, retrieval-based context
construction, summarization, and agentic decomposition \citep{zou2024seconds, huang2025frag, ren2026videorag, rege2026agentic}.
These methods reduce the visual context presented to the MLLM and can
improve single-video reasoning when relevant evidence can be retrieved or
summarized reliably. However, they typically leave evidence aggregation
implicit in a prompt, summary, or selected frame set, and are not designed
to explicitly separate evidence finding from cross-video binding. In
contrast, HOLMES separates finding, linking, and readout, making
cross-video evidence aggregation inspectable.

\begin{table*}[t]
  \centering
  \caption{Comparison of representative video benchmarks. Parentheses in the task column give subtask counts. Multi-video and Multi-view indicate whether a benchmark requires reasoning across videos and viewpoints, respectively.}
  \label{tab:benchmark_comparison}
  \resizebox{\textwidth}{!}{%
  \begin{tabular}{lcccccc}
    \toprule
    Benchmark & \# Videos & \# QA & Avg. len. (s) & \# Tasks & Multi-video & Multi-view \\
    \midrule
    MVBench \citep{li2024mvbench} & 3,641 & 4,000 & 16 & 20 & \textcolor{red}{\ding{55}} & \textcolor{red}{\ding{55}}  \\
    LongVideoBench \citep{wu2024longvideobench} & 3,763 & 6,678 & 473 & 17 & \textcolor{red}{\ding{55}} & \textcolor{red}{\ding{55}}  \\
    Video-MME \citep{fu2025video} & 900 & 2,700 & 1,017 & 30 & \textcolor{red}{\ding{55}} & \textcolor{red}{\ding{55}}  \\
    MLVU \citep{zhou2025mlvu} & 1,730 & 3,102 & 930 & 9 & \textcolor{red}{\ding{55}} & \textcolor{red}{\ding{55}}  \\
    All-Angles Bench \citep{yeh2026seeing} & 90 & 2,132 & / & 6 & \textcolor{red}{\ding{55}} & \textcolor{DarkGreen}{\ding{51}} \\
    MVU-Eval \citep{peng2025mvu} & 4,959 & 1,824 & $<$60 & 8 & \textcolor{DarkGreen}{\ding{51}} & \textcolor{DarkGreen}{\ding{51}}  \\
    CVBench \citep{zhu2026cvbench} & 1,315 & 1,000 & 106.6 & 3 (15) & \textcolor{DarkGreen}{\ding{51}} & \textcolor{DarkGreen}{\ding{51}}  \\
    CrossVid \citep{li2026crossvid} & 5,331 & 9,015 & 215 & 10 & \textcolor{DarkGreen}{\ding{51}} & \textcolor{DarkGreen}{\ding{51}}  \\
    \midrule
    \textbf{CLoVR-Bench (Ours)} & \textbf{400} & \textbf{2,000} & \textbf{3,018} & \textbf{14 (36)} & \textcolor{DarkGreen}{\ding{51}} & \textcolor{DarkGreen}{\ding{51}} \\
    \bottomrule
  \end{tabular}%
  }
\end{table*}

\section{CLoVR-Bench: Benchmarking Cross-Long-Video Reasoning}
\label{sec:taxonomy}

To systematically evaluate cross-long-video understanding beyond isolated
task performance, CLoVR-Bench introduces a hierarchical taxonomy that
decomposes this capability into progressively harder stages: seeing clearly,
finding accurately, and reasoning coherently. Under this framework,
CLoVR-Bench instantiates 14 task types and 36 subtasks. 
\ding{182} \textbf{Comparative Analysis} tests localized perception through
Attribute and State Comparison (ASC), Existence and Counting (EC), Temporal
Analysis (TA), Spatial Analysis (SA), and Optical Character Recognition (OCR).
\ding{183} \textbf{Tracking and Retrieval} tests long-range evidence search
through Cross-Video Identity Association (CIA), State Evolution Tracking
(SET), and Precision Detail Retrieval (PDR).
\ding{184} \textbf{Integrated Reasoning} tests synthesis through Event
Reconstruction (ER), Causal Reasoning (CR), Psychological and Social
Reasoning (PSR)~\citep{luo2026unveiling, luo2024panosent}, Domain Knowledge Application (DKA), Multi-Source Consistency
Verification (MSCV), and Integrated Summarization (IS).
Detailed definitions of all tasks are provided in Appendix~\ref{sec:subtask-definitions},
and Figure~\ref{fig:statistics} reports per-subtask item counts and group statistics.

We construct CLoVR-Bench through a human-led pipeline with targeted
assistance from LLMs and VLMs. Expert annotators first curate long-form
videos from publicly available web platforms and form source groups that
match our subtask definitions, including spatiotemporal patterns, entity
correspondences, and causal structures. This manual grouping provides the
cross-video semantic alignment that automated retrieval alone cannot
reliably ensure. For each video group, annotators author the question,
answer, and evidence annotation. When the supporting evidence is localized,
they mark the relevant temporal regions; when it depends on holistic
narrative or causal understanding, they assign a global-semantic tag
indicating that support is distributed across the video group rather than
confined to a single interval. This scheme grounds localized Comparative
Analysis and Tracking and Retrieval items while accommodating higher-order
Integrated Reasoning questions.
We then use LLMs to draft plausible distractors and polish question
phrasing, with all edits verified by annotators; each final item has
four answer options. LLM assistance is
restricted to wording and distractor construction rather than cross-video
QA generation, which is prone to hallucinated relations. As a final
shortcut probe, each candidate is tested with compact open-source VLMs.
Items solved by these limited-access models are returned to annotators for
targeted revision, since they often contain shortcuts such as text-only
answerability, option leakage, weak distractors, or memorized cues.
Revised items re-enter the filter until they pass (Figure~\ref{fig:pipeline}). Further details on the
data construction and quality control processes are provided in
Appendix~\ref{app:construction}.

\begin{figure}[!t]
    \centering
    \includegraphics[width=1.0\linewidth]{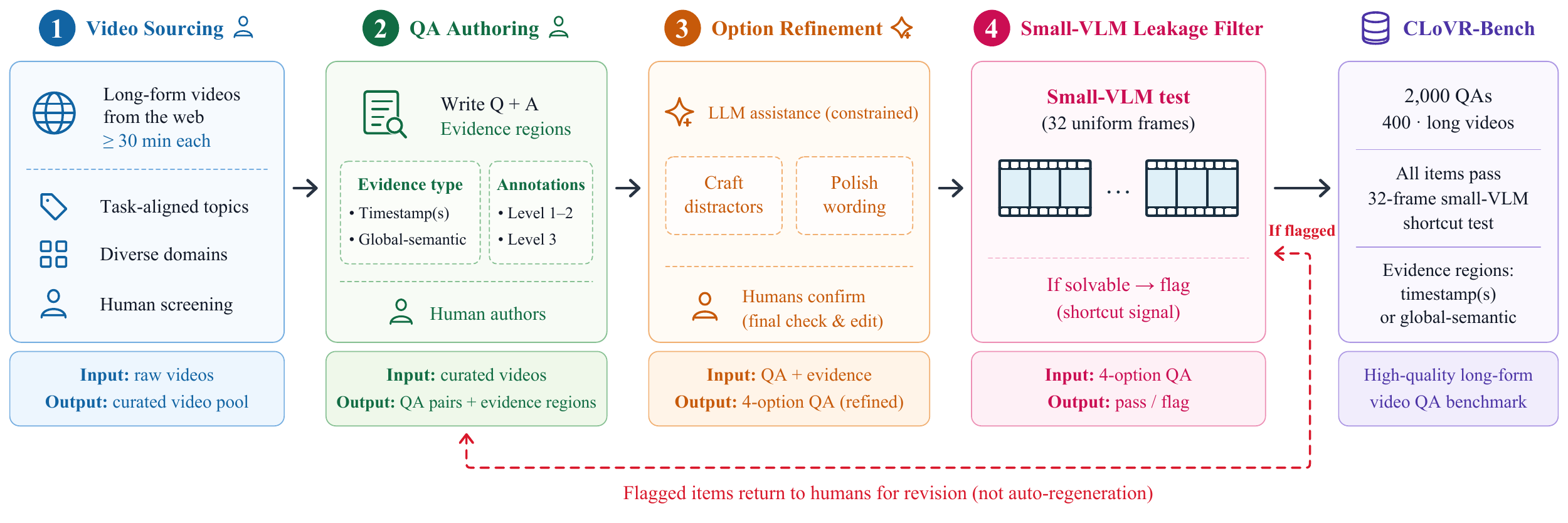}
    \caption{Pipeline of CLoVR-Bench data construction. The process consists of four main stages.}
    \label{fig:pipeline}
\end{figure}

\begin{figure}[!t]
    \centering
    \includegraphics[width=1.0\linewidth]{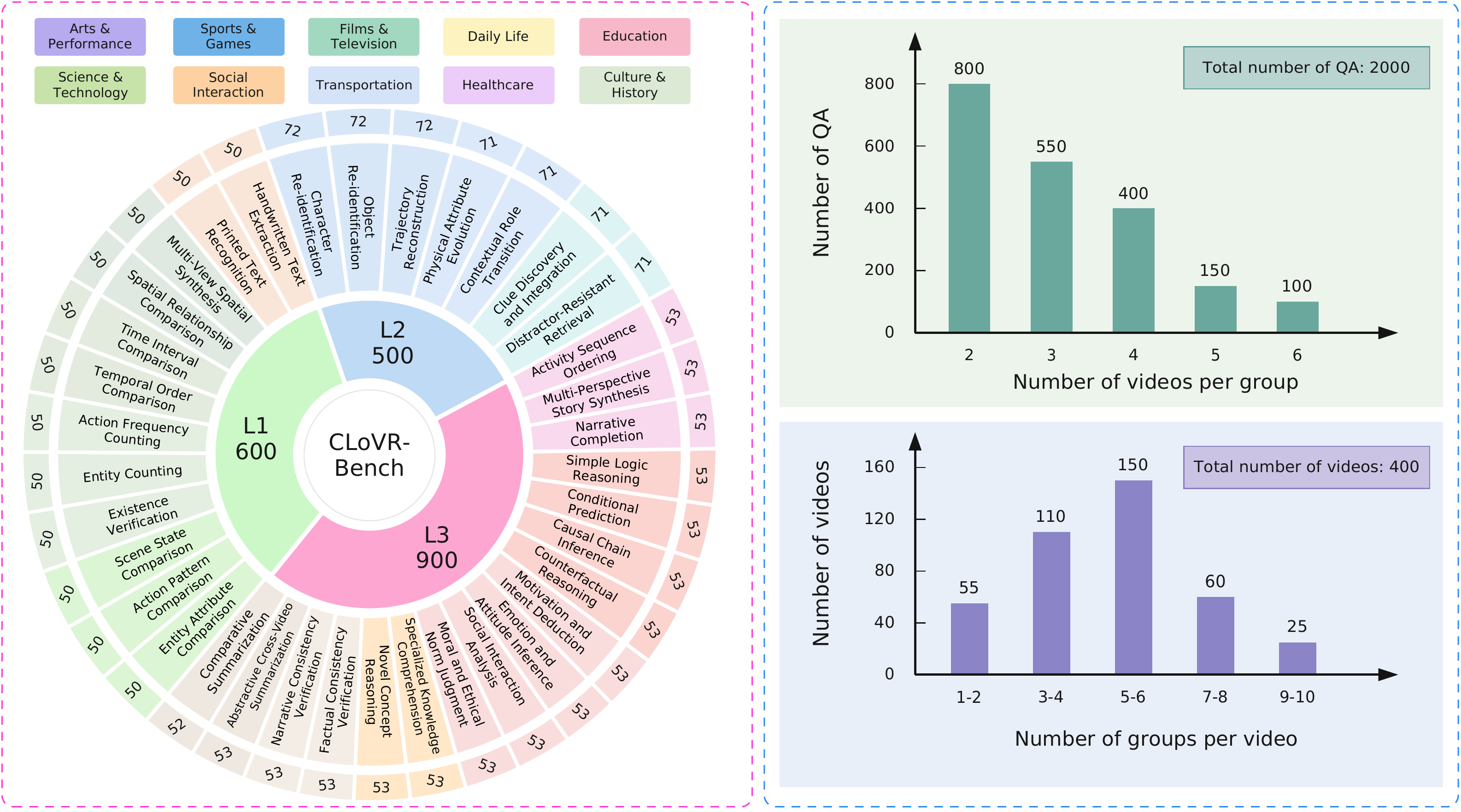}
    \caption{CLoVR-Bench statistics and task categories. It comprises 36 subtasks across diverse video domains; the outer ring gives the number of QA items per subtask. We also present the number of videos per group and the number of groups each video appears in.}
    \label{fig:statistics}
\end{figure}

\section{HOLMES: Hypothesis-driven Observation, Linking, and Multi-source Evidence Synthesis}
\label{sec:overview}

\begin{figure}[!t]
    \centering
    \includegraphics[width=1.0\linewidth]{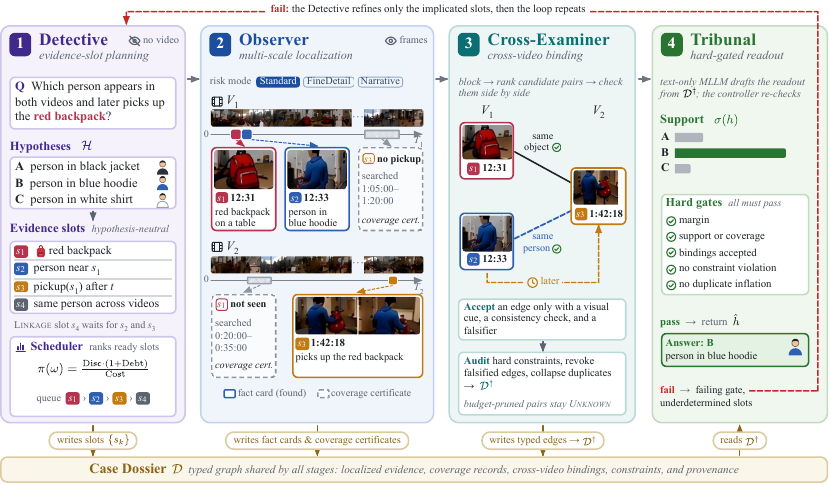}
    \caption{HOLMES Workflow. The four-stage agentic framework consists of the Detective, Observer, Cross-Examiner, and Tribunal, with a shared Case Dossier carrying evidence across stages.}
    \label{fig:workflow}
\end{figure}

Cross-long-video reasoning has two separable operations: locating sparse
decisive moments inside long videos, and linking the resulting evidence
across streams. Collapsing these operations into option-conditioned search
risks turning localization into answer confirmation, while collapsing videos
into summaries risks inventing correspondences that were never visually checked.
HOLMES treats finding and linking as separate stages
(Figure~\ref{fig:workflow}; Algorithm~\ref{alg:holmes}).
Given a question and candidate answers, the \textbf{Detective} plans
evidence slots that discriminate among options without committing to any one
of them: compact records of what visual evidence to find and what attribute
to read after localization. The \textbf{Observer}
fills these slots from the videos, writing fact cards when evidence is found
and coverage certificates when a search fails. The \textbf{Cross-Examiner}
links evidence across videos through side-by-side visual checks. The
\textbf{Tribunal} reads the resulting graph and returns an answer only when
support, binding validity, consistency, and de-duplication checks pass.
The shared state is the \emph{Case Dossier} $\mathcal{D}$, a typed graph
that stores localized evidence, coverage records, cross-video bindings,
constraints, and provenance across the loop.

\subsection{Detective: Evidence-Slot Planning}
\label{sec:detective}

The Detective transforms a question $q$ and its candidate options into a
hypothesis set $\mathcal{H}$, whose elements are the answer options, and a
set of typed evidence slots $\{s_k\}$ whose collective filling will
discriminate among them. The Detective sees no visual input, so no
unverified visual claim can leak into the slot space. Each slot searches
for an event whose occurrence can be verified without choosing an answer;
readout attributes such as color, count, or identity are filled only after
localization. The same localized event can update all options without
option-conditioned search.
Standard slots carry a state envelope: visual states expected
immediately before and after the event. The event, pre-state, or post-state
can trigger localization, allowing coarse anchors to bracket events they do
not directly capture. Slots are typed as \textsc{Intra},
\textsc{Linkage}, \textsc{Aggregate}, or \textsc{Narrative}; linkage slots
wait for dependency fact cards, and narrative slots are reserved for
chapter-scale support. Risk mode follows a fixed rubric:
\textsc{FineDetail} for text or small/transient cues, \textsc{Narrative}
for causal or story-state evidence, and \textsc{Standard} otherwise.

Scheduling separates which slot to execute from how it should be localized.
Priority is determined by
the discriminative value of executing a slot instance:
\begin{equation}
  \pi(\omega)
  \;=\;
  \frac{\mathrm{Disc}(s_k, \mathcal{H}, \mathcal{D}) \cdot
        \bigl(1 + \mathrm{Debt}(\omega)\bigr)}
       {\mathrm{Cost}(\omega)},
  \label{eq:schedule}
\end{equation}
where $\mathrm{Disc}$, $\mathrm{Debt}$, and $\mathrm{Cost}$ are deterministic
functions of slot metadata and the current dossier (Appendix~\ref{app:cost}).
Intuitively, $\mathrm{Disc}$ favors slots that separate active hypotheses,
$\mathrm{Debt}$ revisits under-covered evidence, and $\mathrm{Cost}$
penalizes expensive visual searches.
The MLLM proposes semantic slots and discriminators; the controller only
schedules from those records. Risk mode is then used separately to dispatch
each selected instance to its localization strategy and coverage policy.

\subsection{Observer: Multi-Scale State-Transition Localization}
\label{sec:observer}
The Observer is the only module that searches the videos for frames. For each scheduled
slot instance, it dispatches to the localization strategy selected by the
slot's risk mode and emits either fact cards or coverage certificates. It
never emits an answer.
In standard mode, the Observer first labels coarse anchors with local
state relative to the slot predicate, then performs between-bracket
refinement: compatible pre/post anchors open the transition interval,
ambiguous anchors open local zoom windows, and long events are merged or
split by localized readout. The key allocation rule is simple: spend frames
where the state change must have occurred, not around isolated anchors.
Fine-detail mode skips bracketing and uses denser scans plus crops for
text, small objects, or transient cues; narrative mode inspects scene
segments and emits semantic cards for distributed story state. Semantic
cards are secondary evidence: localized fact cards, binding edges, and
constraint edges take precedence whenever available.
When localization produces no fact or semantic card, the Observer issues a
coverage certificate rather than a negative fact. Coverage is
computed from the search trace, not emitted as a subjective MLLM score
(Appendix~\ref{app:coverage}). We enforce an absence invariant: only
sufficiently covered certificates may support absence-dependent hypotheses;
lower coverage creates scheduling debt for a denser recall-ladder pass. For
linkage slots, a fact card in one video opens constrained counterpart
search in the other referenced videos.

\subsection{Cross-Examiner: Cross-Video Binding Graph}
\label{sec:crossexaminer}

The Cross-Examiner makes cross-video binding an explicit operation on
$\mathcal{D}$, rather than asking $\mathcal{M}$ to infer alignments from
pooled textual context.
Candidate binding pairs are first filtered by relation-specific hard
feasibility constraints, such as temporal compatibility when applicable;
entity signatures and scene context are used only as soft priors. The
remaining pairs are ranked to prioritize comparisons whose acceptance or
rejection could affect the active hypotheses, and the top pairs
are shown to $\mathcal{M}$ side by side for the relevant predicate.
Accepted comparisons become typed binding edges only after citing a
discriminating visual cue, a consistency check, and a falsifier, and then
surviving the constraint audit (Appendix~\ref{app:cost}).
Budget-pruned pairs remain \textsc{Unknown}.
Within $\mathcal{D}$, edges encode support, refutation, binding, temporal
order, causal direction, and redundancy. The module audits hard
constraints such as temporal compatibility, identity exclusivity, causal
direction, and narrative contradictions. Edges whose falsifiers are
triggered are revoked or downgraded, dependent stances are recomputed, and
duplicate fact cards are collapsed before scoring
(Appendix~\ref{app:dossier}).

\subsection{Tribunal: Hard-Gated Graph Readout}
\label{sec:tribunal}

Each round closes by reading the answer out of the
deduplicated graph $\mathcal{D}^{\dagger}$. The controller computes the score and
gates below from $\mathcal{D}^{\dagger}$, and only this deterministic check
decides whether an answer is returned. The Tribunal is a text-only MLLM call,
made only when a gate fails, that drafts a readout record. The readout separates investigation
control from final commitment: a soft support-difference score identifies
which hypotheses and slots remain underdetermined, while hard gates decide
whether the graph can support an answer. The score is not a calibrated
probability or a verdict rule; its formal expression is given in
Appendix~\ref{app:cost}.
A hypothesis $\hat h = \arg\max_k \sigma(h_k)$ is returned as the verdict
only when hard gates pass: sufficient margin, admissible positive support
or coverage, accepted binding edges, no active constraint violation, and
no duplicate inflation (formal gates in Appendix~\ref{app:cost}). A
hypothesis cannot win merely because alternatives are weakly refuted or
because duplicated evidence is numerous.
If any gate fails, the Tribunal returns the failing gate, underdetermined
slots, missing discriminators, and bottleneck type (coverage, ambiguity,
linkage, temporal consistency, or aggregation). The Detective refines only
the implicated slots. If the investigation budget is exhausted, the Tribunal
returns an evidence-grounded fallback with an incomplete-verification flag;
for aggregate queries with incomplete coverage, it returns a count
interval. The score guides investigation, while the hard gates determine
whether the graph is strong enough to answer.

\begin{algorithm}[t]
\caption{HOLMES inference loop}
\label{alg:holmes}
\begin{algorithmic}[1]
\Require Question $q$, candidate options $\mathcal{A}$, videos $\mathcal{V}$,
MLLM $\mathcal{M}$, budgets $\mathcal{B}$
\State $(\mathcal{H}, \{s_k\}) \gets
       \textsc{Detective}_{\mathcal{M}}(q, \mathcal{A})$
       \Comment{slot planning; no video access}
\State $\mathcal{D} \gets \emptyset$
\For{each investigation round within $\mathcal{B}$}
  \State $\mathcal{Q} \gets$ rank ready slot instances by Eq.~\ref{eq:schedule},
         dispatch by risk mode, and truncate according to $\mathcal{B}$
  \State $(\mathcal{F}, \mathcal{C}) \gets
         \textsc{Observer}_{\mathcal{M}}(\mathcal{Q}, \mathcal{V})$
         \Comment{fact/semantic cards $\mathcal{F}$, coverage certs $\mathcal{C}$}
  \State $\mathcal{D}^{\dagger} \gets
         \textsc{CrossExaminer}_{\mathcal{M}}
         (\mathcal{D} \cup \mathcal{F} \cup \mathcal{C}, \mathcal{H})$
         \Comment{block-then-rank, bind, audit, dedupe, tag}
  \State $\{\sigma(h)\}_{h \in \mathcal{H}} \gets$
         Eq.~\ref{eq:support} over $\mathcal{D}^{\dagger}$
  \State $\hat h \gets \arg\max_{h \in \mathcal{H}} \sigma(h)$
  \If{\textsc{GatesPass}$(\hat h, \mathcal{D}^{\dagger})$}
     \State \Return $\hat h$ with dossier provenance
  \EndIf
  \State $g \gets$ failed gates and bottlenecks from $\textsc{Tribunal}_{\mathcal{M}}$
  \State $\{s_k\} \gets
         \textsc{Detective}_{\mathcal{M}}.\textsc{Refine}
         (\{s_k\}, \mathcal{D}^{\dagger}, g)$
  \State $\mathcal{D} \gets \mathcal{D}^{\dagger}$
\EndFor
\State \Return fallback over the latest dossier with incomplete-verification flag
\end{algorithmic}
\end{algorithm}

\section{Experiments}
We evaluate 13 MLLMs, covering closed-source GPT \citep{hurst2024gpt4o, openai2025gpt41} and Gemini \citep{comanici2025gemini} systems and open-source Qwen2.5-VL \citep{bai2025qwen25vltechnicalreport}, Qwen3-VL \citep{bai2025qwen3}, InternVL2.5 \citep{chen2024expanding}, InternVL3 \citep{zhu2025internvl3}, and LLaVA-OneVision \citep{li2024llava} families.
Following MVU-Eval \citep{peng2025mvu}, each video receives a uniform 32-frame budget. Frames are grouped by source video, marked with explicit video identifiers, and placed before the question and answer options in a single multimodal context. Unless a model requires a different interface, frames are resized with aspect ratio preserved and the longer side capped at 720 pixels.
For models with specific resolution requirements, we follow the recommended input resolution while keeping the same 32-frame-per-video budget.
The 720-pixel cap applies to this protocol; denser settings trade spatial
resolution for temporal coverage (Appendix~\ref{app:sampling}). Additional
model evaluations are reported in Appendix~\ref{app:recent_models}.

\begin{table*}[t]
\centering
\caption{Performance on CLoVR-Bench. Task abbreviations are defined in Appendix~\ref{sec:subtask-definitions}. \colorbox{myblue}{Blue} marks the best open-source model, and \colorbox{myred}{Red} marks the best closed-source model. Numbers in \textcolor{red}{(red)} report absolute improvement over base model. The best model result in each column is in \textbf{bold}. Model rows report the mean over three runs; the human row is a single blind solve per item (Appendix~\ref{app:human_reliability}).}
\label{tab:benchmark_results}
\resizebox{\textwidth}{!}{%
\begin{tabular}{l c ccccc ccc cccccc}
\toprule
\multirow{2}{*}{\textbf{Models}} & \multirow{2}{*}{\textbf{Overall}}
& \multicolumn{5}{c}{\textbf{Comparative Analysis}}
& \multicolumn{3}{c}{\textbf{Tracking \& Retrieval}}
& \multicolumn{6}{c}{\textbf{Integrated Reasoning}} \\
\cmidrule(lr){3-7} \cmidrule(lr){8-10} \cmidrule(lr){11-16}
& & ASC & EC & TA & SA & OCR
& CIA & SET & PDR
& ER & CR & PSR & DKA & MSCV & IS \\
\midrule
Human & 88.3 & 92.0 & 84.7 & 80.0 & 91.0 & 94.0
& 90.3 & 87.3 & 84.5
& 89.3 & 92.9 & 85.8 & 92.5 & 83.0 & 88.6 \\
\midrule
\rowcolor{gray!15}\multicolumn{16}{l}{\textit{Closed-Source Models}} \\
GPT-4o \citep{hurst2024gpt4o}            & 38.2 & 48.2 & 40.4 & 34.0 & 52.3 & 56.7 & 41.5 & 38.7 & 32.6 & 31.7 & 37.1 & 24.5 & 36.2 & 26.1 & 34.6 \\
GPT-4.1 \citep{openai2025gpt41}           & 40.9 & 51.8 & 43.6 & 37.3 & 55.7 & 60.3 & 44.1 & 41.5 & 35.4 & 34.2 & 39.8 & 26.4 & 38.4 & 28.0 & 36.5 \\
Gemini-2.0-Flash \citep{comanici2025gemini}  & 35.9 & 45.6 & 37.8 & 31.3 & 49.7 & 53.3 & 39.2 & 36.6 & 30.5 & 30.0 & 35.4 & 22.8 & 34.0 & 24.5 & 32.4 \\
Gemini-2.5-Pro \citep{comanici2025gemini}    & \cellcolor{myred}44.2 & \cellcolor{myred}54.2 & \cellcolor{myred}47.3 & \cellcolor{myred}41.0 & \cellcolor{myred}59.7 & \cellcolor{myred}64.3 & \cellcolor{myred}47.2 & \cellcolor{myred}44.6 & \cellcolor{myred}38.0 & \cellcolor{myred}37.5 & \cellcolor{myred}43.2 & \cellcolor{myred}29.7 & \cellcolor{myred}41.2 & \cellcolor{myred}31.4 & \cellcolor{myred}39.7 \\
\midrule
\rowcolor{gray!15}\multicolumn{16}{l}{\textit{Open-Source Models $<$10B}} \\
Qwen2.5-VL-7B \citep{bai2025qwen25vltechnicalreport}      & 26.7 & 33.6 & 26.7 & 22.3 & 37.0 & 39.3 & 29.3 & 26.3 & 22.5 & 23.5 & 27.5 & 16.7 & 26.4 & 18.6 & 24.4 \\
Qwen3-VL-8B \citep{bai2025qwen3}                          & 31.9 & 40.4 & 32.7 & 27.3 & 44.0 & 46.7 & 34.4 & 31.5 & 26.5 & 27.5 & 32.4 & 20.6 & 31.4 & 22.6 & 29.2 \\
InternVL2.5-8B \citep{chen2024expanding}                  & 29.0 & 36.4 & 29.3 & 24.3 & 40.0 & 42.7 & 31.5 & 28.6 & 24.2 & 25.4 & 29.7 & 18.4 & 28.6 & 20.4 & 26.7 \\
InternVL3-8B \citep{zhu2025internvl3}                     & 30.9 & 39.3 & 31.3 & 26.3 & 42.7 & 45.3 & 33.3 & 30.5 & 25.6 & 26.6 & 31.4 & 19.8 & 30.5 & 21.7 & 28.3 \\
LLaVA-OneVision-7B \citep{li2024llava}                    & 26.4 & 33.1 & 26.4 & 22.3 & 36.3 & 38.7 & 28.7 & 26.1 & 22.3 & 23.3 & 27.2 & 16.4 & 25.8 & 18.2 & 24.1 \\
\midrule
\rowcolor{gray!15}\multicolumn{16}{l}{\textit{Open-Source Models $>$70B}} \\
Qwen2.5-VL-72B \citep{bai2025qwen25vltechnicalreport}     & 36.5 & 45.8 & 38.4 & 32.0 & 49.3 & 52.7 & 39.2 & 36.6 & 30.8 & 31.4 & 36.5 & 23.9 & 35.2 & 25.5 & 33.3 \\
InternVL2.5-78B \citep{chen2024expanding}                 & 34.2 & 42.4 & 35.6 & 29.7 & 46.3 & 49.3 & 36.4 & 34.0 & 28.6 & 29.4 & 34.6 & 22.3 & 33.6 & 24.2 & 31.7 \\
InternVL3-78B \citep{zhu2025internvl3}                    & \cellcolor{myblue}37.8 & \cellcolor{myblue}47.1 & \cellcolor{myblue}39.6 & \cellcolor{myblue}33.7 & \cellcolor{myblue}51.3 & \cellcolor{myblue}54.7 & \cellcolor{myblue}40.7 & \cellcolor{myblue}37.8 & \cellcolor{myblue}32.4 & \cellcolor{myblue}32.3 & \cellcolor{myblue}37.6 & \cellcolor{myblue}24.7 & \cellcolor{myblue}36.5 & \cellcolor{myblue}26.7 & \cellcolor{myblue}34.3 \\
LLaVA-OneVision-72B \citep{li2024llava}                   & 32.9 & 41.1 & 33.8 & 28.3 & 44.7 & 47.3 & 35.3 & 32.6 & 27.5 & 28.3 & 33.5 & 21.5 & 32.4 & 23.3 & 30.5 \\
\midrule
\textbf{HOLMES} (Qwen2.5-VL-7B)
  & 41.0 & 42.4 & 40.2 & 37.3 & 46.7 & 49.3 & 43.5 & 42.5 & 37.3 & 39.4 & 43.7 & 30.3 & 42.5 & 37.7 & 40.6 \\
\specialrule{0em}{-1pt}{-1pt}
  & \scriptsize\textcolor{red}{(+14.3)} & \scriptsize\textcolor{red}{(+8.8)} & \scriptsize\textcolor{red}{(+13.5)} & \scriptsize\textcolor{red}{(+15.0)} & \scriptsize\textcolor{red}{(+9.7)} & \scriptsize\textcolor{red}{(+10.0)} & \scriptsize\textcolor{red}{(+14.2)} & \scriptsize\textcolor{red}{(+16.2)} & \scriptsize\textcolor{red}{(+14.8)} & \scriptsize\textcolor{red}{(+15.9)} & \scriptsize\textcolor{red}{(+16.2)} & \scriptsize\textcolor{red}{(+13.6)} & \scriptsize\textcolor{red}{(+16.1)} & \scriptsize\textcolor{red}{(+19.1)} & \scriptsize\textcolor{red}{(+16.2)} \\
\textbf{HOLMES} (Gemini-2.5-Pro)
  & \textbf{54.8} & \textbf{59.3} & \textbf{55.6} & \textbf{52.7} & \textbf{63.3} & \textbf{67.3} & \textbf{61.4} & \textbf{58.7} & \textbf{50.5} & \textbf{50.3} & \textbf{54.7} & \textbf{41.5} & \textbf{53.1} & \textbf{46.5} & \textbf{51.7} \\
\specialrule{0em}{-1pt}{-1pt}
  & \scriptsize\textcolor{red}{(+10.6)} & \scriptsize\textcolor{red}{(+5.1)} & \scriptsize\textcolor{red}{(+8.3)} & \scriptsize\textcolor{red}{(+11.7)} & \scriptsize\textcolor{red}{(+3.6)} & \scriptsize\textcolor{red}{(+3.0)} & \scriptsize\textcolor{red}{(+14.2)} & \scriptsize\textcolor{red}{(+14.1)} & \scriptsize\textcolor{red}{(+12.5)} & \scriptsize\textcolor{red}{(+12.8)} & \scriptsize\textcolor{red}{(+11.5)} & \scriptsize\textcolor{red}{(+11.8)} & \scriptsize\textcolor{red}{(+11.9)} & \scriptsize\textcolor{red}{(+15.1)} & \scriptsize\textcolor{red}{(+12.0)} \\
\bottomrule
\end{tabular}%
}
\end{table*}

\subsection{CLoVR-Bench Evaluation Results and Analysis}
\label{sec:benchmark_eval}
Table~\ref{tab:benchmark_results} reports per-task accuracies for
13 models and two HOLMES instantiations, one on a small open backbone
and one on a strong closed backbone. Four patterns stand out. First, accuracy drops
monotonically from L1 to L3 for every base model, showing that
long-range evidence search (L2) and cross-video synthesis (L3) are
genuinely harder than localized perception (L1), not artifacts of
weaker recognition. Second, three subtasks remain hard regardless
of model scale: TA in L1, where temporal reasoning is hard even
when intervals are given; and PSR and MSCV in L3, which require
narrative grounding and explicit cross-video binding that current
MLLMs do not handle well. CR and DKA are the easiest L3 subtasks
because they can be solved by the LLM's commonsense once a few
visual cues are extracted, so the L3 average should be read together
with MSCV, PSR, and IS when comparing methods.

\begin{wraptable}{r}{0.48\linewidth}
  \centering
  \caption{Sensitivity analysis on CLoVR-Bench.}
  \label{tab:sensitivity}
  \small
  \setlength{\tabcolsep}{4pt}
  \renewcommand{\arraystretch}{0.95}
  \begin{tabular}{llcc}
    \toprule
    Factor & Setting & Acc. & $\Delta$ \\
    \midrule
    \multirow{3}{*}{Frames per video}
    & 32  & 26.7 & -- \\
    & 64  & 28.5 & \textcolor{gainblue}{$\uparrow$ +1.8} \\
    & 128 & 29.2 & \textcolor{gainblue}{$\uparrow$ +2.5} \\
    \midrule
    \multirow{2}{*}{\# Videos}
    & 2    & 30.4 & -- \\
    & 4+   & 22.6 & \textcolor{lossred}{$\downarrow$ -7.8} \\
    \midrule
    \multirow{2}{*}{Duration per video}
    & 30 to 60 min & 29.5 & -- \\
    & 60+ min      & 23.7 & \textcolor{lossred}{$\downarrow$ -5.8} \\
    \midrule
    \multirow{3}{*}{Evidence sparsity}
    & Dense       & 33.6 & -- \\
    & Sparse      & 26.5 & \textcolor{lossred}{$\downarrow$ -7.1} \\
    & Needle-like & 19.8 & \textcolor{lossred}{$\downarrow$ -13.8} \\
    \bottomrule
  \end{tabular}
\end{wraptable}
Third, model scale
helps L1 more than L3, and the weakest 7B models fall below 25 on
PSR and MSCV, suggesting systematic option biases and evidence misses
rather than uniformly random guessing.
Humans stay at or above 80 on every subtask. For every model, the largest
model--human gap is on PSR, and the next largest gaps are also L3
subtasks (ER, MSCV, DKA, or CR); TA shows a smaller gap because it is
also the hardest subtask for humans.
Fourth, HOLMES improves both backbones, with the smallest gain on L1
and the largest gain on MSCV. This pattern is consistent with the
design: L1 questions already provide timestamps so finding adds
little, while L2 and cross-video L3 questions require the explicit
finding and linking that HOLMES introduces.

\paragraph{Difficulty-factor analysis.}
To identify which data factors most affect cross-long-video reasoning,
we measure Qwen2.5-VL-7B accuracy under four conditions. Duration and
Evidence sparsity partition all QA pairs into disjoint subsets,
\# Videos contrasts two-video queries with queries over four or more
videos, and Frames per video re-runs the full benchmark at three
sampling budgets. Evidence sparsity is determined
from the annotated supporting intervals: Dense ($>$10\% coverage and
visually salient), Sparse ($\geq$1\% and $\leq$10\% coverage with
moderate salience), and Needle-like ($<$1\% coverage or visually
subtle). Three patterns emerge from Table~\ref{tab:sensitivity}. First,
adding frames improves accuracy, but with rapidly diminishing returns.
Second, accuracy drops sharply on 4+ video and 60+ min queries
under the same per-video frame budget, indicating that the bottleneck
is cross-video and long-context interference rather than per-video
coverage. Third, evidence sparsity has the largest effect, with
Needle-like cases falling below random accuracy. This suggests that
when the model cannot locate the key evidence, it tends to commit to
plausible distractors rather than guess uniformly. More frames mitigate
visual undercoverage but do not resolve the finding and linking
failures in sparse and multi-video queries, which is the gap HOLMES
targets.

\subsection{Evaluating the Effectiveness of HOLMES}
\label{sec:holmes_results}
No prior method specifically targets cross-long-video reasoning, so
we adapt two families of representative long-video methods to this
setting and compare them with HOLMES under the same Qwen2.5-VL-7B
backbone and a ceiling of 32 unique source frames per video. This ceiling
does not match cumulative visual tokens or model calls. Resource accounting
and comparisons with common token and call ceilings are given in
Appendices~\ref{app:resources} and~\ref{app:matched_budgets}.
Table~\ref{tab:holmes_main} shows that performance grows in the order
keyframe selection $<$ video agents $<$ HOLMES, with
HOLMES achieving the best result on every level. The lead is smallest
on Comparative, where existing methods already handle per-video
evidence finding when intervals are given, and grows on Tracking and
Integrated, where locating sparse evidence under cross-video
interference and binding evidence across videos become the
bottleneck.

\begin{table*}[t]
  \centering
\caption{Comparison with representative long-video baselines on CLoVR-Bench.
  All methods use Qwen2.5-VL-7B and a 32-frame/video external source-frame cap; cumulative tokens and calls are not matched. The best result in each column is in \textbf{bold}.}
  \label{tab:holmes_main}
  \small
  \setlength{\tabcolsep}{4.8pt}
  \renewcommand{\arraystretch}{0.93}
  \begin{tabular}{l cccc}
    \toprule
    \textbf{Method} & \textbf{Comparative Analysis} & \textbf{Tracking \& Retrieval} & \textbf{Integrated Reasoning} & \textbf{Overall} \\
    \midrule
    \rowcolor{gray!15}\multicolumn{5}{l}{\textit{Keyframe-Selection Based}} \\
    AKS \citep{tang2025adaptive}        & 35.4 & 29.7 & 26.5 & 30.4 \\
    FOCUS \citep{zhu2025focus}          & 36.8 & 31.2 & 27.6 & 31.7 \\
    Q-Frame \citep{zhang2025q}          & 38.1 & 32.6 & 28.9 & 33.0 \\
    \midrule
    \rowcolor{gray!15}\multicolumn{5}{l}{\textit{Agent-Based}} \\
    VideoAgent \citep{fan2024videoagent} & 39.5 & 34.2 & 30.4 & 34.5 \\
    LVAgent \citep{chen2025lvagent}      & 40.4 & 36.6 & 32.9 & 36.4 \\
    \midrule
    \textbf{HOLMES (Ours)}
      & \textbf{43.2} 
      & \textbf{41.1}
      & \textbf{39.0}
      & \textbf{41.0} \\
    \bottomrule
  \end{tabular}
\end{table*}

\Needspace{12\baselineskip}
\paragraph{Generalization to long-video benchmarks.}\mbox{}\par
\begin{wraptable}{r}{0.48\textwidth}
  \centering
  \caption{Generalization to video benchmarks.}
  \label{tab:holmes_generalization}
  \footnotesize
  \setlength{\tabcolsep}{3.5pt}
  \renewcommand{\arraystretch}{0.93}
  \begin{tabular}{l cc}
    \toprule
    \textbf{Method} & \textbf{LongVideoBench} & \textbf{MLVU} \\
    \midrule
    Qwen2.5-VL-7B
      & 54.7 & 70.2 \\
    \quad + \textbf{HOLMES}
      & \textbf{58.4} \footnotesize\textcolor{red}{(+3.7)}
      & \textbf{72.5} \footnotesize\textcolor{red}{(+2.3)} \\
    \midrule
    InternVL3-8B
      & 62.3 & 71.4 \\
    \quad + \textbf{HOLMES}
      & \textbf{65.5} \footnotesize\textcolor{red}{(+3.2)}
      & \textbf{73.6} \footnotesize\textcolor{red}{(+2.2)} \\
    \bottomrule
  \end{tabular}
\end{wraptable}

CLoVR-Bench targets cross-long-video reasoning, but HOLMES's
finding-and-linking design is generic and should also help on
single-video long-form benchmarks where evidence localization alone
is the main bottleneck. We therefore apply HOLMES as an
inference-time wrapper on top of two open-source base models and
evaluate on LongVideoBench (validation accuracy) \citep{wu2024longvideobench} and the MLVU dev
set (M-Avg over its 7 multiple-choice tasks) \citep{zhou2025mlvu}. HOLMES improves both
backbones on both benchmarks (Table~\ref{tab:holmes_generalization}).
The gains are smaller than on CLoVR-Bench, as expected: neither
benchmark stresses cross-video binding, so only the finding stage
of HOLMES is fully exercised. The improvement is nonetheless
consistent across two distinct backbones and two benchmark suites,
indicating transfer beyond the proposed taxonomy. Under common frame,
token, and call ceilings, the HOLMES--LVAgent confidence intervals on these
two single-video benchmarks include zero; the multi-video MVU-Eval gain
remains significant (Appendix~\ref{app:generalization}).

\begin{figure}[t]
  \centering
  \includegraphics[width=1.0\linewidth]{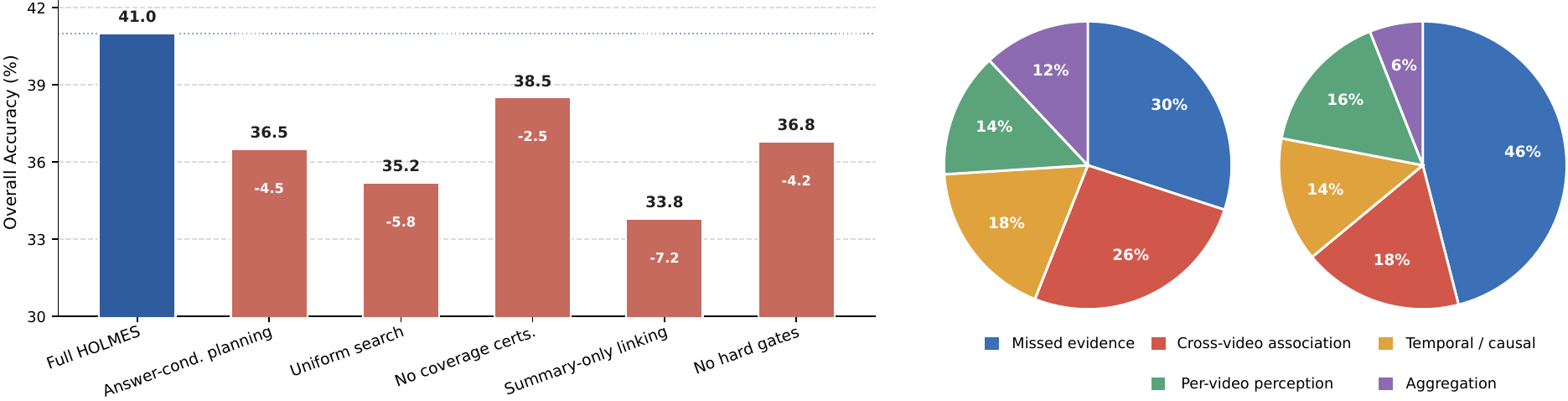}
      \vspace{-4mm}
    \caption{Ablation and error analysis on CLoVR-Bench. Left: overall accuracy
    of HOLMES variants. Right: error distributions for HOLMES (left pie) and the
    uniform-sampling baseline (right pie).}
  \label{fig:ablation_error}
\end{figure}

\subsection{Ablation Studies and Error Analysis}
We replace each stage of the
finding-linking-readout loop with a simpler alternative, keeping the
base model and budget fixed. Replacing visual binding with summary-only linking causes the
largest drop, since cross-video binding is the operation no other
stage can recover. Uniform frame search and answer-conditioned
planning come next, both targeting the finding stage. Removing the
hard readout gates produces a moderate drop concentrated on
high-confusion options, while removing coverage certificates is the
mildest, consistent with this stage governing only absence-dependent
items. The four stages are therefore complementary rather than
redundant, and linking is the single most consequential stage for
cross-long-video reasoning.

We manually inspect 200 incorrect predictions for HOLMES and for the
uniform-sampling baseline, both built on Qwen2.5-VL-7B
(Figure~\ref{fig:ablation_error}). The baseline is dominated by
missed evidence, which alone accounts for 46\% of its errors. HOLMES
cuts this share to 30\% through risk-conditioned localization, while
the share of cross-video association errors rises from 18\% to 26\%,
close behind missed evidence. This shift is consistent with the
ablation: as finding errors decline, linking accounts for a growing
share of the remaining errors. Per-video perception and
temporal/causal reasoning together account for roughly one-third of
HOLMES errors and indicate that future gains lie in tighter visual
verification within localized regions, not only in expanding retrieval
coverage.

\section{Conclusion}
\label{sec:conclusion}
We introduced CLoVR-Bench, a comprehensive benchmark for reasoning across
multiple long-form videos, organized by a three-level taxonomy over 14
tasks and 36 subtasks. Our evaluation shows that current MLLMs struggle
not only because videos are long, but also because decisive evidence is
sparse and must be explicitly linked across streams. We further proposed
HOLMES, a training-free framework that turns cross-long-video QA from
monolithic prompting into structured evidence acquisition, visual binding,
and hard-gated graph readout over an auditable Case Dossier. Our results
suggest that future progress on cross-long-video reasoning will require
systems that can both search selectively and verify cross-video relations,
rather than merely scale frame budgets or summarize longer contexts.
Together, CLoVR-Bench and HOLMES provide a diagnostic testbed and an
interpretable inference baseline for this direction.

\paragraph{Limitations.}
The benchmark covers multiple-choice QA over public videos. HOLMES adds
inference cost that grows with the number and length of input videos
(Appendix~\ref{app:scaling}), and it only partially recovers from retrieval
and binding errors (Appendix~\ref{app:robustness}). Human solvers view
complete videos without a frame cap, so model--human gaps are not measured
under matched viewing budgets. We discuss these limitations and the intended
use of the benchmark further in Appendix~\ref{app:responsible}.

\begin{ack}
This work is supported by the Ministry of Education, Singapore, under its MOE AcRF TIER 3 Grant
(MOE-MOET32022-0001).
The authors declare no competing interests.
\end{ack}

\clearpage

\bibliographystyle{plainnat}
\bibliography{references}

\clearpage

\appendix

\section*{Appendix}

In the appendix, we provide definitions of all CLoVR-Bench tasks
and subtasks
(\hyperref[sec:subtask-definitions]{Section~\ref*{sec:subtask-definitions}}),
the complete dataset construction and quality-control procedure
(\hyperref[app:construction]{Section~\ref*{app:construction}}), human
baseline and annotation-reliability details
(\hyperref[app:human_reliability]{Section~\ref*{app:human_reliability}}), the HOLMES
implementation protocol and responsible-use discussion
(\hyperref[sec:implementation]{Section~\ref*{sec:implementation}}--
\hyperref[app:responsible]{\ref*{app:responsible}}), the module prompts and
output schemas
(\hyperref[app:holmes_prompts]{Section~\ref*{app:holmes_prompts}}), the
Case Dossier schema
(\hyperref[app:dossier]{Section~\ref*{app:dossier}}), coverage functions
(\hyperref[app:coverage]{Section~\ref*{app:coverage}}), scheduling,
localization, and binding details
(\hyperref[app:cost]{Section~\ref*{app:cost}}), and the default HOLMES
budget policy
(\hyperref[app:budget]{Section~\ref*{app:budget}}). Additional evaluations,
resource accounting, budget-controlled comparisons, and robustness analyses
are provided in \hyperref[app:additional]{Section~\ref*{app:additional}}.

\section{Task Definitions}
\label{sec:subtask-definitions}

This appendix provides the formal definitions of all 36 subtasks instantiated 
under our three-level taxonomy. Each definition specifies the cognitive focus 
of the subtask and the principal capability it is designed to probe.

\subsection{Comparative Analysis}

\subsubsection{Attribute and State Comparison (ASC)}

\noindent\textbf{Entity Attribute Comparison.} 
Compares static visual attributes of entities across videos, including color, 
shape, size, and other directly observable physical properties. Given two or 
more localized clips, the model must qualitatively contrast these attributes 
between corresponding entities, with no requirement for inference about 
temporal evolution or causal relationships.

\noindent\textbf{Action Pattern Comparison.} 
Evaluates the comparison of dynamic single-agent action patterns across 
videos, focusing on execution style, technique, and kinematic characteristics 
(e.g., the entry posture of two divers). To disambiguate from multi-entity 
interaction analysis, the comparison is restricted to behaviors performed by 
a single individual or to symmetric behaviors performed independently by 
separate agents.

\noindent\textbf{Scene State Comparison.} 
Targets holistic environmental contrast, including ambient lighting, 
tidiness, weather conditions, and overall atmosphere. Unlike fine-grained 
attribute comparison, this subtask emphasizes the gestalt impression of a 
scene, requiring models to integrate diffuse visual cues into a coherent 
qualitative judgment.

\subsubsection{Existence and Counting (EC)}

\noindent\textbf{Existence Verification.} 
Probes whether models can confirm or deny the presence of a specified target 
(an entity, attribute, or action) within designated portions of given videos. 
The verification is binary in nature and requires careful visual inspection 
rather than inference.

\noindent\textbf{Entity Counting.} 
Evaluates static counting of distinct entities (e.g., people, vehicles, 
animals) within and across video segments. Models must perform accurate 
enumeration and either provide totals or compare counts between videos.

\noindent\textbf{Action Frequency Counting.} 
Targets dynamic counting of repetitive actions or events (e.g., the number 
of squats performed). The frequency comparison may be intra-video or 
cross-video, but never requires causal interpretation of why such events 
occur.

\subsubsection{Temporal Analysis (TA)}

\noindent\textbf{Temporal Order Comparison.} 
Compares the relative ordering of events between two or more videos using 
only surface-level timing information. Crucially, the events compared are 
designed to be causally independent (e.g., distinct news segments in a 
broadcast), explicitly avoiding cases where temporal order implies 
causation, which would belong to Level~3.

\noindent\textbf{Time Interval Comparison.} 
Evaluates the contrast of durations or inter-event intervals across videos, 
such as which of two athletic routines lasted longer. Judgments require only 
direct timing observation, not reasoning about why one interval differs 
from another.

\subsubsection{Spatial Analysis (SA)}

\noindent\textbf{Spatial Relationship Comparison.} 
Focuses on comparing directly perceivable spatial relationships across 
videos, such as the relative positions, orientations, and layouts of 
objects or agents. Typical instances involve before–after layout changes 
(e.g., furniture rearrangement) viewed from a consistent perspective.

\noindent\textbf{Multi-View Spatial Synthesis.} 
Requires the integration of complementary spatial information from videos 
recorded at different viewpoints to recover details that are occluded in 
any single view (e.g., inferring an object hidden in a frontal shot via a 
side-rear shot). It tests the ability to fuse multi-perspective evidence 
into a unified spatial representation.

\subsubsection{Optical Character Recognition (OCR)}

\noindent\textbf{Printed Text Recognition.} 
Evaluates the recognition and semantic interpretation of standardized 
printed text appearing in video scenes (e.g., signage, posters, slide 
content). Although the visual modality differs from coarse object 
recognition, the cognitive demand remains at the perception level.

\noindent\textbf{Handwritten Text Extraction.} 
Evaluates the recognition of non-standard handwritten content (e.g., 
blackboard derivations, sticky notes, manuscripts), introducing additional 
challenges of legibility and stylistic variance compared to printed text.

\subsection{Tracking and Retrieval}

\subsubsection{Cross-Video Identity Association (CIA)}

\noindent\textbf{Character Re-identification.} 
Requires models to identify the same person across different videos despite 
variations in clothing, environment, lighting, or viewpoint. The model must 
maintain a stable identity representation that persists through such 
surface-level changes.

\noindent\textbf{Object Re-identification.} 
Analogous to character re-identification but applied to inanimate objects, 
this subtask tracks an object's reappearance and circulation across long 
videos. Negative cases (i.e., the object does not reappear) are deliberately 
included to prevent shallow heuristic matching.

\noindent\textbf{Trajectory Reconstruction.} 
Requires the integration of multiple long videos—typically from disjoint 
camera feeds—to reconstruct the complete movement path of a 
person or vehicle. It tests the ability to chain together fragmented 
spatiotemporal evidence into a coherent trajectory.

\subsubsection{State Evolution Tracking (SET)}

\noindent\textbf{Physical Attribute Evolution.} 
Tracks gradual or abrupt changes in observable physical attributes of an 
entity (e.g., a character's hairstyle and facial appearance, a glacier's 
coverage area) across temporally separated videos. The model must identify 
the trajectory of change rather than merely the endpoints.

\noindent\textbf{Contextual Role Transition.} 
Follows changes in an entity's functional role across different contexts 
(e.g., a bottle of whisky used as a beverage in one scene and as an 
antiseptic in another). Such transitions are inferred from observed usage 
patterns rather than from explicit annotations, requiring contextual 
sensitivity.

\subsubsection{Precision Detail Retrieval (PDR)}

\noindent\textbf{Clue Discovery and Integration.} 
Requires the model to recover sparse, easily overlooked details from 
different long videos and combine them to produce the answer (e.g., a 
product model named in one video and its release year shown in another). It 
places high demands on long-context memory and cross-video information 
binding.

\noindent\textbf{Distractor-Resistant Retrieval.} 
Evaluates retrieval robustness when the queried target is accompanied by 
visually similar distractors (e.g., two red sports cars with different 
racing numbers appearing in different videos). The model must precisely 
localize the queried instance without confusing it with the distractor.

\subsection{Integrated Reasoning}

\subsubsection{Event Reconstruction (ER)}

\noindent\textbf{Activity Sequence Ordering.} 
Requires the model to recover the original procedural ordering of activities 
depicted across multiple videos (e.g., washing $\rightarrow$ cutting 
$\rightarrow$ cooking vegetables). It tests procedural reasoning over 
related but temporally disjoint events.

\noindent\textbf{Multi-Perspective Story Synthesis.} 
Synthesizes multiple long videos that document the same complex event from 
different viewpoints (e.g., broadcast footage and spectator recordings) into 
a single coherent narrative. The model must reconcile partial and potentially 
complementary observations to select the account best supported by the
available videos.

\noindent\textbf{Narrative Completion.} 
Requires the model to infer missing intermediate events given only the 
preceding and following narrative segments (e.g., the protagonist trapped 
in a cave at the end of one video appears safe at home in the next). This 
bridging inference draws on both observed evidence and plausibility 
reasoning.

\subsubsection{Causal Reasoning (CR)}

\noindent\textbf{Simple Logic Reasoning.} 
Probes single-step cause--effect inferences spanning videos (e.g., a stain
in one video is directly attributable to a spill in another). It tests
cross-video causal grounding without requiring a multi-hop causal chain.

\noindent\textbf{Conditional Prediction.} 
Presents an explicit rule, warning, or physical condition in one video and 
a triggering action in another, requiring the model to predict the 
necessary consequence according to the established condition. It tests 
rule application across video boundaries.

\noindent\textbf{Causal Chain Inference.} 
Demands recovery of multi-hop causal chains in which an outcome arises from 
a sequence of intermediate causes (e.g., embezzlement $\rightarrow$ 
substandard construction $\rightarrow$ cursory inspection $\rightarrow$ 
extreme rainfall $\rightarrow$ bridge collapse). The model must trace the 
chain back to its root cause rather than stopping at proximate ones; 
distractor options correspond to non-root links to penalize shallow 
attribution.

\noindent\textbf{Counterfactual Reasoning.} 
Perturbs an established condition in one video and asks the model to deduce 
how outcomes in subsequent videos would change (e.g., if the protagonist 
had not encountered the doctor in a prior video, which downstream events 
would no longer occur). It tests reasoning over hypothetical alternative 
worlds while preserving causal consistency.

\subsubsection{Psychological and Social Reasoning (PSR)}

\noindent\textbf{Motivation and Intent Deduction.} 
Infers the underlying intentions behind characters' actions by integrating 
behavioral evidence with prior contextual setup (e.g., a tactical plan 
revealed in an earlier video explains an apparently irrational order on 
the battlefield).

\noindent\textbf{Emotion and Attitude Inference.} 
Draws on both observed expressions and historical relational context to 
infer complex affective states. Surface-level cues are often insufficient 
or misleading without context from additional videos (e.g., a stoic 
coach's tear interpreted as pride rather than sorrow).

\noindent\textbf{Social Interaction Analysis.} 
Examines group dynamics, role assignments, and collaborative behaviors 
within social events (e.g., distinguishing the planner from the executor 
within a crew during a coordinated operation). It requires inference over 
multi-agent interaction patterns.

\noindent\textbf{Moral and Ethical Norm Judgment.}
Evaluates whether observed behaviors violate stated or widely recognized
ethical, professional, or social norms (e.g., a physician breaching patient
confidentiality by sharing case details socially). The item is grounded in
the depicted actions and context rather than in an open-ended value debate.

\subsubsection{Domain Knowledge Application (DKA)}

\noindent\textbf{Specialized Knowledge Comprehension.} 
Requires the application of established domain expertise (e.g., physical 
laws, biological mechanisms) to interpret phenomena observed in the videos. 
The model must map abstract principles to concrete visual events (e.g., 
explaining a racing accident via Bernoulli's principle introduced in a 
companion video), rather than only checking whether two sources are
mutually consistent.

\noindent\textbf{Novel Concept Reasoning.} 
Emphasizes on-the-fly learning of newly introduced—and often 
counter-intuitive—concepts presented in one video, then applying them to 
interpret another (e.g., a fictional culture in which nodding signifies 
refusal). It evaluates rapid knowledge acquisition and disciplined 
suppression of contradictory pretraining priors, rather than rote recall 
of pre-existing knowledge.

\subsubsection{Multi-Source Consistency Verification (MSCV)}

\noindent\textbf{Factual Consistency Verification.} 
Checks whether claims or depictions across the videos are consistent with
established real-world facts, requiring the model to detect anachronisms or
factual contradictions (e.g., an AK-47 appearing in a 1942 Stalingrad
setting). Unlike Domain Knowledge Application, the task is verification of
consistency, not explanation by applying a specialized principle.

\noindent\textbf{Narrative Consistency Verification.} 
Checks internal narrative coherence within fictional content, where 
external truth is irrelevant. The model must detect self-contradictions 
among claims and depictions across videos (e.g., a character claims never 
to have visited Paris, yet appears beneath the Eiffel Tower in another 
video).

\subsubsection{Integrated Summarization (IS)}

\noindent\textbf{Abstractive Cross-Video Summarization.} 
Requires judging which candidate summary best fuses complementary
information from multiple long videos with different focal points (e.g., a
launch keynote, an independent review, and a market analysis). The selected
summary must cover the central evidence without introducing unsupported
claims.

\noindent\textbf{Comparative Summarization.} 
Emphasizes contrast rather than fusion. The model must identify which
candidate summary best captures divergences in narrative stance, focus, or
framing across videos covering the same event (e.g., an official documentary
versus an independent investigative piece). It tests recognition of
perspective and framing while remaining within the multiple-choice format.

\section{Dataset Construction}
\label{app:construction}
This appendix expands on the construction pipeline, providing procedural
detail, model configurations, and quality-control criteria.

\subsection{Video Sourcing}

All source videos are collected from publicly available web platforms.
We enforce a strict minimum
duration of 30 minutes per video for the long-form evaluation setting.
Rather than relying on automated retrieval alone (e.g., caption similarity
or keyword matching), expert annotators select source groups. For each
candidate QA, annotators identify videos whose joint content exhibits the
spatiotemporal patterns, entity correspondences, or causal structures
required by the corresponding subtask definition. We provide annotators
with: (i) the target subtask's formal definition and exemplar QA pairs,
(ii) a checklist of inter-video relations the group must support (e.g.,
shared entities for re-identification, temporal precedence for causal-chain
inference, complementary perspectives for multi-view spatial synthesis),
and (iii) a duration guideline ensuring no video falls below the 30-minute
floor. This human-led sourcing step reduces topically related but
relationally underspecified groups, which otherwise lead to trivial or
unanswerable questions.

\subsection{QA Authoring and Evidence Annotation}

Once a video group is curated, annotators directly compose the question, the
correct answer, and a set of supporting evidence annotations. We deliberately
do not use LLMs for QA generation itself, because pilot inspection of
LLM-generated cross-video QA pairs revealed two recurring failure modes:
hallucinated cross-video relationships not present in the videos, and
over-reliance on surface-level patterns that single-video reasoning can
already exploit.
For evidence annotation, every QA pair is tagged with one of two annotation
types:

\begin{itemize}
    \item \textbf{Bounded evidence regions.} For QA pairs whose answers can
    be supported by specific video segments, annotators mark the timestamps
    in each relevant video where supporting evidence appears. A single QA may
    have multiple disjoint evidence intervals spanning multiple videos. These
    items predominantly populate Level~1 (Comparative Analysis) and Level~2
    (Tracking and Retrieval) tasks.
    \item \textbf{Global-semantic items.} For QA pairs whose answers require
    holistic understanding, such as narrative arc, causal trajectory,
    thematic coherence, or social-psychological inference, and cannot be
    reduced to bounded intervals, annotators mark the item as
    \textit{global-semantic}. These items predominantly populate Level~3
    (Integrated Reasoning) tasks.
\end{itemize}

This dual annotation scheme is structurally aligned with our three-level
taxonomy.

\subsection{Distractor Generation and Phrasing Refinement}

For multiple-choice items, plausible and confusable distractors are essential
to benchmark difficulty. We use GPT-5.1 \citep{openai2025gpt51} and
Gemini-2.5-Pro \citep{comanici2025gemini} as writing assistants for this stage, providing them with the question, correct answer,
video-group metadata, and task definition. This stage is text-only: the
writing assistants do not process videos. The models are prompted to:
(i) generate three to five plausible distractors that share surface features
with the correct answer, (ii) ensure distractors are factually incorrect
when verified against the video content, and (iii) suggest minor phrasing
refinements to remove ambiguity.

Annotators then review every model-suggested distractor and phrasing change.
The reviewer confirms that the rewritten options preserve the original task
intent, remain consistent with the formal subtask definition, and introduce
genuine confusability rather than superficial variation. Suggestions that
violate these criteria are rejected; suggestions that partially satisfy them
are edited by the annotator before adoption. Each final item retains three
distractors, giving four answer options. LLM involvement is limited to
lexical and option-level refinement, where outputs remain easy to verify
against ground truth, rather than to QA generation.

\subsection{Small-VLM Leakage Filtering}

For CLoVR-Bench, candidate items are checked for shortcuts from text,
options, surface frames, and pre-training memorization. Items should require
reasoning over multiple long-form videos rather than a single language-only
or surface-level cue.

We address this with a small-VLM probe. Each candidate QA pair is presented
to two compact open-source vision-language models, Qwen3-VL-2B
\citep{bai2025qwen3} and InternVL3.5-2B \citep{wang2025internvl35}, under the same input setting used at downstream evaluation:
32 frames per video sampled uniformly from the full duration, with frames
resized so that the longer side is at most 720 pixels.
This probe is used as a shortcut detector rather than as a measure of model
capacity. Under sparse uniform sampling from several 30+ minute videos,
compact VLMs have limited access to the decisive evidence and limited
capacity for long multi-video binding. When either small VLM solves a
candidate item, the item is flagged for revision. We classify the typical
shortcut modes as:

\begin{itemize}
    \item \textbf{Text-only answerability.} The question and options imply
    the answer without requiring video content.
    \item \textbf{Option-level leakage.} Options leak the correct answer
    through length asymmetry, lexical specificity, formatting cues, or
    distractor implausibility.
    \item \textbf{Distractor weakness.} Distractors are implausible enough
    that elimination yields the correct answer regardless of video content.
    \item \textbf{Pre-training memorization.} For items grounded in
    well-known films, public events, or widely discussed videos, the model may
    have memorized the answer from web text during pre-training.
\end{itemize}

Items flagged by either small VLM enter the revision loop described next.

\subsection{Human Revision Loop and Final Quality Control}

Flagged items are not discarded or auto-regenerated by an LLM. Instead, they
are returned to the original annotator with the small-VLM diagnostic
indicating the suspected shortcut category. The annotator performs targeted
revision, such as rewriting the question, rebalancing distractors, or, in
rare cases, replacing one or more source videos in the group, and resubmits
the item. The item then re-enters the leakage filter. This loop iterates
until the item passes both small-VLM probes.

After leakage filtering, every candidate undergoes a final independent
human quality-control review by an annotator who did not author the original
item. The reviewer verifies: (i) factual correctness of the marked answer
against the videos, (ii) correctness and completeness of evidence-region
annotations, (iii) genuine reliance on cross-video integration, meaning the
item must be unanswerable from any single video alone, (iv) consistency with
the formal subtask definition, and (v) absence of residual ambiguity. Items
failing this review are returned for further revision; items passing it
enter the final benchmark. The completed CLoVR-Bench contains 2{,}000
verified QA pairs grounded in 400 long-form videos, each reviewed through
human quality control and a multi-model small-VLM shortcut probe.

\subsection{Group and Duration Statistics}
\label{app:dataset_stats}

Items are balanced across subtasks: each of the 12 Comparative Analysis
subtasks has 50 items, the 7 Tracking and Retrieval subtasks have 71--72
items each, and the 17 Integrated Reasoning subtasks have 52--53 items
each, giving 600, 500, and 900 items per level
(Figure~\ref{fig:statistics}).
The 400 videos form 512 source groups, with a median of four QA pairs per
group (interquartile range: 3--5).
Queries contain two to six videos: 800 queries use two videos, 950 use
three or four, and 250 use five or six. Video duration has minimum,
median, 90th percentile, and maximum values of 30.0, 47.8, 76.4, and
130.0 minutes, respectively.

\section{Human Baseline and Annotation Reliability}
\label{app:human_reliability}

\paragraph{Annotator pool and expertise.}
CLoVR-Bench was produced by expert annotators with prior experience in
video QA annotation, multimodal dataset auditing, or domain-specific video
analysis. Before contributing final items, annotators completed a calibration
round covering all three taxonomy levels, evidence-interval marking,
cross-video-link annotation, and ambiguity rejection. Calibration examples
were not included in the benchmark. Annotators worked from written task
definitions and checklists.

\paragraph{Human row in Table~\ref{tab:benchmark_results}.}
The reported human accuracy is not computed from the authors of the QA
items and does not use gold evidence intervals. Solvers were drawn from the
annotator pool with item-level conflict blocking. Each final item was assigned
to a solver who had not authored or quality-controlled that item. Unlike the
model rows, which report the mean over three runs, the human row reflects a
single blind solve per item: repeated solves of the same item by the same
person are not independent. Reliability is instead assessed by the overlap
audit below. Solvers received the same question and options as models and could
inspect the complete source videos with pause, rewind, and manual scrubbing,
but they did not see the annotated supporting intervals, cross-video links,
or the correct answer. We use this protocol for the human row in
Table~\ref{tab:benchmark_results}.

\paragraph{Overlap audit.}
To audit answer reliability, 600 items stratified by level, task family,
number of videos, and evidence sparsity received two additional blind
solves, yielding three independent answers per item. Disagreements were
adjudicated by a senior annotator using the
full videos and the evidence-marking guidelines. The final answer key was
updated only when adjudication found a genuine ambiguity or annotation error;
otherwise the original key was retained.

\paragraph{Evidence annotation checks.}
For bounded-evidence items, the independent reviewer verified both answer
correctness and timestamp coverage. Items whose answer required evidence
outside the marked regions were returned for revision. Global-semantic items were audited by
checking whether the answer required distributed narrative, causal, or
social evidence rather than a single local interval.

\section{Implementation Protocol}
\label{sec:implementation}

HOLMES is implemented as a deterministic inference controller around a base
MLLM. The controller, rather than the model, owns the search state, budget
allocation, Dossier updates, and termination rule. Each module produces a
schema-constrained record; malformed records are repaired by a single
format-only retry, and no unstructured final response can bypass the
Dossier. Substituting a different base model changes the local visual
judgments, while the slot-filling loop, graph update rules, and verdict
gates remain fixed.

We use three risk modes to parameterize visual inspection:
\textsc{Standard} for ordinary entity/action slots,
\textsc{FineDetail} for OCR, small objects, handwritten text, and
sub-stride transient cues, and \textsc{Narrative} for chapter-scale slots
whose support is distributed across segments. Failed searches produce
coverage certificates with deterministic coverage values; absence-dependent
hypotheses can cite them only when the computed coverage exceeds the
threshold $\gamma$. The MLLM is responsible for semantic judgments such as
whether a predicate is fine-detail or narrative, whether a local frame shows
a pre-state or post-state, and whether two side-by-side events match. The
controller is responsible only for schema validation, budget accounting,
coverage computation, graph activation, and verdict gates, which it re-checks
on the Tribunal's draft so that no model-proposed verdict bypasses them. Exact module
prompts, Dossier schema, coverage functions, and default controller
settings are provided in
Appendix~\ref{app:holmes_prompts}, Appendix~\ref{app:dossier},
Appendix~\ref{app:coverage}, Appendix~\ref{app:cost}, and
Appendix~\ref{app:budget}.

The final answer is obtained by deterministic graph readout. Since
CLoVR-Bench uses multiple-choice questions, ReadOut returns the selected
option and its provenance chain. For aggregate-style tasks, the selected
count or range option is returned only when the Dossier establishes a
separating interval over competing candidates; otherwise the answer is
marked as incompletely verified.

\section{Limitations and Responsible Use}
\label{app:responsible}

\paragraph{Limitations.}
CLoVR-Bench focuses on multiple-choice reasoning over publicly available
long-form videos, so it does not cover every language, domain, interaction
style, or open-ended generation setting. Its global-semantic annotations
support narrative and causal evaluation, but they are less temporally
localized than bounded evidence regions. HOLMES is training-free and
interpretable, but it still depends on the base MLLM's local visual
perception and semantic judgments. Its iterative search and side-by-side
binding also increase inference cost relative to a single-pass prompt, and
coverage certificates should be read as evidence of what was searched
rather than a proof that an event is absent. Controlled perturbations
(Appendix~\ref{app:robustness}) show that refinement and constraint audits
recover only part of the loss from missing fact cards or corrupted
bindings. Human solvers have unrestricted manual access to complete videos,
so model--human gaps are not comparisons under matched viewing budgets.

\paragraph{Data and assets.}
Each CLoVR-Bench item consists of a question, answer options, the answer,
a task label, and per-video evidence timestamps over a group of source
videos. The videos were collected from publicly available web platforms and
remain the property of their original creators. The benchmark is intended
solely for non-commercial research use. HOLMES prompts, schemas,
and controller settings are given in
Appendices~\ref{app:holmes_prompts}--\ref{app:budget} to support
reproduction.

\paragraph{Compute.}
All reported experiments are inference-only; closed-source systems are
evaluated through their public APIs. We report the per-video frame budget
and HOLMES controller settings in the main paper and Appendix~\ref{app:budget};
measured calls, tokens, and latency are reported in
Appendix~\ref{app:resources}. The Qwen2.5-VL-7B measurements use one
H100-80GB at batch size one. Appendix~\ref{app:scaling} reports scaling
with video count and duration; runtime remains dependent on the serving
stack.

\paragraph{Annotation labor and broader impact.}
CLoVR-Bench is created by expert annotators following written task
definitions, evidence-marking instructions, and quality-control checklists.
Annotators are compensated for data curation and annotation labor according
to applicable local minimum-wage or institutional requirements, and the work
does not collect private participant data or conduct an intervention on
human subjects. The benchmark can support safer evaluation of long-video
MLLMs by exposing failures in evidence retrieval, cross-video linking, and
unsupported answering. Possible misuse includes applying stronger long-video
reasoning systems to sensitive or private video collections; the benchmark
is therefore intended for non-commercial research use only, should not be
used to identify or profile individuals, and should be applied only to data
for which users have appropriate rights and consent.

\section{Prompts and Schemas}
\label{app:holmes_prompts}

This appendix specifies the controller-facing prompts and output schemas
used by HOLMES. The exact wording can be adapted to a model provider's
formatting requirements, but the fields are fixed. MLLM module outputs are
parsed as JSON; invalid outputs are repaired once by a format-only retry.
The scheduler is not an additional agent module: it is a deterministic
controller routine whose records use the same schema discipline.

\begin{center}
\begingroup
\small
\setlength{\tabcolsep}{4pt}
\renewcommand{\arraystretch}{1.08}
\arrayrulecolor{PromptRule}
\begin{tabular}{@{}>{\raggedright\arraybackslash}p{0.18\textwidth}
                >{\raggedright\arraybackslash}p{0.27\textwidth}
                >{\raggedright\arraybackslash}p{0.32\textwidth}
                >{\raggedright\arraybackslash}p{0.13\textwidth}@{}}
\toprule
\rowcolor{PromptTableHead}
\textbf{Component} & \textbf{Input} & \textbf{Output record} & \textbf{Call type} \\
\midrule
Shared instruction & Module-specific payload & JSON-only grounding and abstention rules & System \\
Detective & Question, options, dossier summary & Decision slots, hypotheses, evidence slots & MLLM \\
Scheduler record & Evidence-slot pool, dossier graph, budget & Ready slot instances and estimated cost & Deterministic \\
Observer & Scheduled slot, frames or segments, references & Fact cards, semantic cards, coverage certificates & MLLM \\
Cross-Examiner & Dossier updates and pair budget & Binding, redundancy, stance, and revocation edges & MLLM \\
Tribunal & Deduplicated dossier graph and hypotheses & Draft scores, gates, verdict, missing-evidence report; re-checked by the controller & MLLM (text-only) \\
\bottomrule
\end{tabular}
\endgroup
\end{center}

\subsection{Shared System Instruction}

All modules receive the following shared instruction.
\begin{promptcard}{Shared System Instruction}
You are one module in HOLMES, a training-free framework for
cross-long-video reasoning. You must not answer the user
question directly unless you are the Tribunal. Return only
valid JSON matching the requested schema. Ground every
non-neutral claim in a fact card, semantic card, coverage
certificate, or accepted binding edge. If evidence is
insufficient, use "unknown" rather than guessing.
\end{promptcard}

\subsection{Detective Prompt}

The Detective receives the question, answer options, and the active
Dossier summary. It emits implementation-level decision slots, hypotheses,
and evidence slots.
\begin{promptcard}{Detective Prompt: Evidence-Slot Planner}
Module: Detective.
Input: question, options, active_dossier_summary.
Task:
1. Create decision slots and one hypothesis per answer option.
2. Create typed evidence slots s_k = (p, r, lambda, m, c,
   tau, V, dep, disc).
3. Ensure each search predicate p is option-discriminating but
   answer-neutral.
4. Specify readout attribute r, link variable lambda, risk
   mode m, coverage requirement c, scope, dependencies, and
   discriminators. Assign risk by rubric:
   Standard = ordinary event with reliable state envelope;
   FineDetail = OCR/small object/handwriting/transient cue or
   no persistent aftermath; Narrative = chapter-level causal,
   social, or narrative state. Do not inspect or infer from
   video content.
Return JSON:
{
  "decision_slots": [
    {"slot_id": "...", "slot_type": "choice|aggregate",
     "alternatives": ["..."], "status": "open|resolved"}
  ],
  "hypotheses": [
    {"hypothesis_id": "...", "slot_id": "...", "claim": "..."}
  ],
  "evidence_slots": [
    {
      "evidence_slot_id": "...",
      "decision_slot_id": "...",
      "predicate": "...",
      "readout_attribute": "...",
      "link_variable": "none|...",
      "state_envelope": {"pre": "...", "event": "...", "post": "..."},
      "scope": {"videos": ["..."], "time_range": "unknown|..."},
      "slot_type": "intra|linkage|aggregate|narrative",
      "risk_mode": "Standard|FineDetail|Narrative",
      "risk_rationale": "...",
      "coverage_requirement": {"min_cov": 0.0,
                               "min_duration_sec": "unknown|..."},
      "dependencies": ["fact_card_or_binding_id"],
      "discriminators": [
        {"hypothesis_pair": ["h_i", "h_j"],
         "readout_attribute": "...",
         "separating_condition": "..."}
      ]
    }
  ]
}
\end{promptcard}

\subsection{Scheduler Record Schema}

The scheduler ranks ready slot instances by Eq.~\ref{eq:schedule}. It is
implemented deterministically by the controller; no MLLM call is used for
this step. Its output record is:
\begin{promptcard}{Scheduler Record: Deterministic Slot Selection}
Component: SchedulerRecord.
Input: evidence_slot_pool, active_dossier_graph,
remaining_frame_budget.
Task:
Select ready slot instances. A slot is ready only if all
dependencies are satisfied. Rank by Disc * (1 + Debt) / Cost.
Use risk_mode only to choose localization strategy and coverage
threshold, not to inflate priority. Compute Cost from expected
anchors/segments plus refinement budget.
Return JSON:
{
  "scheduled_instances": [
    {
      "instance_id": "...",
      "evidence_slot_id": "...",
      "video_id": "...",
      "time_scope": "...",
      "reference_ids": ["..."],
      "risk_mode": "Standard|FineDetail|Narrative",
      "priority_reason": "...",
      "disc": 0,
      "cost": 0,
      "estimated_cost": {"frames": 0, "calls": 0}
    }
  ]
}
\end{promptcard}

\subsection{Observer Prompt}

The Observer fills scheduled evidence slots according to risk mode.
\begin{promptcard}{Observer Prompt: Risk-Conditioned Evidence Writer}
Module: Observer.
Input: scheduled_instance, evidence_slot, sampled_frames_or_segments,
reference_evidence_if_any, remaining_budget.
Task:
If risk_mode is Standard, perform coarse anchor labeling and
between-bracket refinement. If risk_mode is FineDetail, perform
dense scan and crop inspection. If risk_mode is Narrative, write
segment-level semantic cards. Write coverage certificates for
failed searches; never write a negative fact.
Return JSON:
{
  "anchor_state_labels": [
    {"anchor_time": "...",
     "state": "Pre|Event|Post|Ambiguous|Absent",
     "visible_cues": ["..."]}
  ],
  "fact_cards": [
    {"entry_id": "...", "evidence_slot_id": "...", "video_id": "...",
     "interval": ["...", "..."], "readout": {"attribute": "...",
     "value": "..."}, "supporting_frames": ["..."],
     "visual_confidence": 1, "evidentiary_confidence": 1}
  ],
  "semantic_cards": [
    {"entry_id": "...", "evidence_slot_id": "...", "video_id": "...",
     "segment": ["...", "..."], "narrative_state": "...",
     "entity_roster": ["..."], "causal_hooks": ["..."],
     "visual_confidence": 1, "evidentiary_confidence": 1}
  ],
  "coverage_certificates": [
    {"entry_id": "...", "evidence_slot_id": "...", "video_id": "...",
     "searched_scope": "...", "risk_mode": "...", "stride_sec": 0,
     "searched_fraction": 0.0, "temporal_coverage": 0.0,
     "visual_sufficiency": 0.0, "coverage": 0.0,
     "admissible_for_absence": false,
     "recall_ladder_required": true}
  ]
}
\end{promptcard}

\subsection{Cross-Examiner Prompt}

The Cross-Examiner constructs and audits the binding graph.
\begin{promptcard}{Cross-Examiner Prompt: Binding-Graph Auditor}
Module: Cross-Examiner.
Input: active_dossier_graph, new_fact_cards, new_semantic_cards,
new_coverage_certificates, pair_budget.
Task:
1. Apply relation-specific hard feasibility rejection.
2. Score remaining candidates using entity-signature and
   scene-context compatibility as soft signals.
3. Prioritize pairs whose acceptance or rejection could affect
   active hypotheses, then compare top pairs side-by-side.
4. Mark a binding accepted only when decision=accept, visual
   and evidentiary confidences pass threshold, required cue,
   consistency check, and falsifier are present, and no hard
   constraint is violated.
5. Add binding, temporal, causal, redundancy, support, and
   refute edges; mark pruned pairs Unknown.
6. Revoke edges whose falsifiers are triggered and retag stances.
Return JSON:
{
  "binding_edges": [
    {"edge_id": "...", "binding_type":
     "SameEntity|SameEvent|TemporalOrder|NarrativeContinuation|Causal",
     "source_entries": ["..."], "target_entries": ["..."],
     "decision": "accept|reject|unknown",
     "discriminating_cue": "...", "consistency_check": "...",
     "falsifier": "...", "visual_confidence": 1,
     "evidentiary_confidence": 1,
     "accepted": false}
  ],
  "redundancy_groups": [
    {"group_id": "...", "representative": "...", "duplicates": ["..."]}
  ],
  "stance_edges": [
    {"entry_or_edge_id": "...", "hypothesis_id": "...",
     "stance": "Support|Refute|Neutral", "preconditions": ["..."]}
  ],
  "revoked_edges": [{"edge_id": "...", "reason": "..."}]
}
\end{promptcard}

\subsection{Tribunal Prompt}

The Tribunal drafts the record below; the controller re-checks
Eq.~\ref{eq:support} and G1--G5 (Appendix~\ref{app:cost}) before accepting a verdict.
\begin{promptcard}{Tribunal Prompt: Gated Graph Readout}
Module: Tribunal.
Input: active_deduplicated_dossier_graph, hypotheses, epsilon, gamma.
Task:
Compute support scores. Return an answer only if G1--G5 pass:
margin, positive support, binding validity, constraint consistency,
and no duplicate inflation. Otherwise return a structured
missing-evidence report.
Return JSON:
{
  "scores": [{"hypothesis_id": "...", "score": 0.0}],
  "gates": [{"gate": "G1|G2|G3|G4|G5",
             "status": "pass|fail", "reason": "..."}],
  "verdict": {"status": "resolved|underdetermined",
              "winner": "...", "answer": "...",
              "provenance": ["..."]},
  "missing_evidence": [
    {"slot_id": "...", "competing_hypotheses": ["..."],
     "missing_discriminator": "...",
     "bottleneck": "coverage|visual_ambiguity|linkage|temporal|aggregation"}
  ]
}
\end{promptcard}

\section{Case Dossier Schema}
\label{app:dossier}

The Case Dossier $\mathcal{D}$ is stored as a typed graph. Node types are
\textsc{DecisionSlot}, \textsc{Hypothesis}, \textsc{EvidenceSlot},
\textsc{FactCard}, \textsc{SemanticCard}, and
\textsc{CoverageCertificate}. Edge types are \textsc{Support},
\textsc{Refute}, \textsc{Neutral}, \textsc{Binding},
\textsc{TemporalOrder}, \textsc{Causal}, \textsc{Constraint},
and \textsc{Redundancy}. Fact and semantic cards store source video,
temporal scope, originating evidence slot, supporting frame or segment
identifiers, and visual/evidentiary confidence. Coverage certificates store
searched scope, search trace, risk mode, computed coverage, and whether the
certificate is admissible for absence support. Every stance edge stores its
preconditions; if a precondition binding is revoked, the edge is
deactivated and recomputed before the next Tribunal call.

Formally, an evidence slot is stored as
\[
  s_k = (p_k, r_k, \lambda_k, m_k, c_k, \tau_k, V_k,
  \mathrm{dep}_k, \mathrm{disc}_k),
\]
where $p_k$ is the option-discriminating but answer-neutral predicate,
$r_k$ is the readout attribute, $\lambda_k$ is an optional link variable,
$m_k$ is the risk mode, $c_k$ is the coverage requirement,
$(\tau_k,V_k)$ is the search scope, and
$\mathrm{dep}_k,\mathrm{disc}_k$ store dependencies and discriminators.

\section{Coverage Functions}
\label{app:coverage}

Coverage is computed from the search trace, not generated as model
self-confidence. For \textsc{Standard} slots,
\begin{equation}
  \mathrm{Cov}_{std}(\omega)
  =
  \min\!\Bigl(
    1,\;
    \tfrac{|\tau_\omega^{\text{searched}}|}{|\tau_\omega|}
    \cdot
    \kappa(\text{stride})
    \cdot
    \eta(\text{state-persistence})
  \Bigr),
  \label{eq:coverage}
\end{equation}
where $\kappa$ decays when anchor density is below the slot's risk-mode
requirement, and $\eta$ reflects whether the event is expected to leave an
observable state-envelope signature. For \textsc{FineDetail} slots, we
separate temporal coverage from visual sufficiency:
\[
  \mathrm{Cov}_{fd}(\omega)=
  \min\!\left(
  \frac{|\tau_\omega^{\text{searched}}|}{|\tau_\omega|}
  \cdot \kappa_{fd}(\text{stride}, d_{\min}),\;
  \nu(\text{resolution},\text{crop}, r_k)
  \right),
\]
where $d_{\min}$ is the slot's minimum-duration assumption and
$\kappa_{fd}=0$ whenever the stride is larger than the duration required
for an admissible absence claim. The visual-sufficiency term $\nu$ is
computed from observable inspection metadata such as whether full
resolution or crop inputs were used, whether the target region was visible,
and whether the readout attribute $r_k$ is legible at that scale. A
full temporal scan with inadequate crops still cannot support an absence
claim. For \textsc{Narrative} slots,
\[
  \mathrm{Cov}_{nar}(\omega)=
  \frac{\sum_j |\tau_j|\,\mathbf{1}[\text{segment }j\text{ inspected}]}
       {|\tau_\omega|},
\]
optionally multiplied by a scene-cut coverage factor when automatic
segmentation fails. Certificates with coverage below $\gamma$ cannot
support absence-dependent hypotheses and instead create coverage debt for
the scheduler.

\section{Scheduling, Localization, and Binding Details}
\label{app:cost}

Each discriminator emitted by the Detective is a record
$(h_i,h_j,r_k,\phi)$ saying that readout attribute $r_k$ can separate
hypotheses $h_i$ and $h_j$ under condition $\phi$. The controller computes
\[
  \mathrm{Disc}(s_k,\mathcal{H},\mathcal{D})
  =
  \sum_{(h_i,h_j,r_k,\phi)\in \mathrm{disc}_k}
  \mathbf{1}[h_i,h_j\text{ are active in }\mathcal{D}]
  \mathbf{1}[\phi\text{ is unresolved in }\mathcal{D}].
\]
Round-zero discrimination is determined by slot metadata emitted from
the answer options rather than by an additional controller-side model call.

The scheduling cost in Eq.~\ref{eq:schedule} is a deterministic proxy for
visual inspection budget:
\[
  \mathrm{Cost}(\omega)=A_{m_k}(\tau_\omega)+R_{m_k}.
\]
For \textsc{Standard}, $A_m(\tau)=\lceil |\tau|/60\,\mathrm{s}\rceil$ and
$R_m$ is the between-bracket refinement budget. For \textsc{FineDetail},
$A_m(\tau)=\lceil |\tau|/15\,\mathrm{s}\rceil$ plus the crop budget. For
\textsc{Narrative}, $A_m(\tau)$ is the number of scene-cut or fallback
segments. We use this only for relative scheduling; reported experiments
still account for actual frames and calls.

For standard-mode refinement, state labels are interpreted as follows.
Compatible neighboring \textsc{Pre} and \textsc{Post} anchors open a
transition interval for densification. \textsc{Ambiguous} anchors or
neighbors that do not form a transition open local zoom windows. Adjacent
\textsc{Event} anchors are merged when their readout and referent are
consistent, and kept as separate fact-card candidates otherwise.

A binding edge is accepted when the Cross-Examiner returns
\textsc{Accept}, provides non-empty discriminating cue, consistency check,
and falsifier fields, has visual confidence at least $\theta_v$ and
evidentiary confidence at least $\theta_e$, and survives the constraint
audit. We set $\theta_v=\theta_e=3$ on the 1--5 schema scale unless
otherwise stated.

Readout uses the support-difference score
\begin{equation}
  \sigma(h_k)
  =
  \sum_{e \in \mathcal{D}^{\dagger}}
  w(e)
  \bigl(\mathbf{1}[e\text{ supports }h_k] -
        \mathbf{1}[e\text{ refutes }h_k]\bigr).
  \label{eq:support}
\end{equation}
This score controls investigation only; the gates below decide whether a
verdict is admissible.

A verdict $\hat h=\arg\max_k\sigma(h_k)$ is accepted only if the
controller confirms that the following readout gates pass: (G1) $\sigma(\hat h)-\max_{k\neq\hat h}\sigma(h_k)\geq
\epsilon$; (G2) $\hat h$ has admissible positive support, with
absence-dependent hypotheses requiring a coverage certificate satisfying
$\mathrm{Cov}\geq\gamma$; (G3) every binding edge contributing to $\hat h$
is accepted and not revoked by the audit; (G4) no active constraint
violation involves evidence supporting $\hat h$; and (G5) support does not
depend on within-redundancy-group duplicates.

\section{HOLMES Budget Policy}
\label{app:budget}

The default policy uses \textsc{Standard} for ordinary entity/action slots,
\textsc{FineDetail} for OCR, small objects, handwritten text, and
sub-stride transient cues, and \textsc{Narrative} for chapter-level
evidence slots. The controller may override the Detective-assigned risk
mode upward in risk, but not downward. A final absence-supporting
certificate must pass at least one recall-ladder step beyond the initial
failed search. Unless otherwise stated, we use the following reproducible
controller settings.
When an experiment specifies an external frame cap, controller proposals are
truncated to that cap before Observer execution.
The stride orders the proposal pool and does not override the external
cap. The parameter $K$ bounds candidate pair comparisons per round, not
MLLM calls: multiple visual pair checks can be packed into one call.
Actual consumption and packing are reported in Appendix~\ref{app:resources}.

\begin{center}
\resizebox{\textwidth}{!}{%
\begin{tabular}{lp{0.72\linewidth}}
\toprule
Parameter & Default setting \\
\midrule
$T$ & 3 investigation rounds \\
$\epsilon$ & 0.4 Tribunal margin \\
$\gamma$ & 0.7 minimum coverage for absence support \\
$K$ & 64 side-by-side binding comparisons per round \\
$\theta_v,\theta_e$ & 3 on the 1--5 binding-confidence scale \\
$b$ & 3 refinement steps per unresolved transition interval \\
Standard stride & 1 frame/minute at full resolution \\
FineDetail stride & 1 frame/15 seconds plus local crops when supported \\
Narrative segments & scene-cut aligned, fallback 5--10 minute partitions \\
$B$ & Raw proposal cap $\min(768,\ \sum_{\omega \in \Omega_t} B(\omega))$ frames per round, before equal-frame truncation \\
\bottomrule
\end{tabular}%
}
\end{center}

\textsc{FineDetail} absence is admissible only when the stride is compatible
with the slot's minimum-duration assumption; otherwise the certificate
remains below $\gamma$ and the system either escalates density through the
recall ladder or returns \textsc{Unknown}.

\clearpage
\section{Additional Experiments and Analyses}
\label{app:additional}
\arrayrulecolor{black}

This section extends the benchmark evaluation with additional backbones,
denser visual inputs, measured resource consumption, controlled budgets,
and injected upstream errors. Scores are percentages. For CLoVR-Bench,
Overall denotes the macro-average over the 14 tasks, averaged over three runs. A shared resource ceiling
limits each method's consumption but does not imply identical realized
consumption. We distinguish unique source frames from cumulative visual
tokens, which also count repeated views and crops.

\subsection{Additional Model Evaluations}
\label{app:recent_models}

Table~\ref{tab:additional_models} extends evaluation to four additional
open models, InternVL3.5-8B \citep{wang2025internvl35},
LLaVA-OneVision-1.5-8B \citep{an2025llavaov15}, Qwen3.5-9B
\citep{qwen2026qwen35}, and Qwen3.6-35B-A3B \citep{qwen2026qwen36}, on all
2{,}000 items. HOLMES improves every evaluated backbone, while substantial
headroom remains.

\begin{table}[htbp]
\centering
\caption{Additional evaluations on all 2{,}000 CLoVR-Bench items.}
\label{tab:additional_models}
\small
\begin{tabular}{lrr}
\toprule
Model & Direct Overall & + HOLMES Overall \\
\midrule
InternVL3.5-8B & 36.9 & 48.7 \\
LLaVA-OneVision-1.5-8B & 38.2 & 49.4 \\
Qwen3.5-9B & 40.5 & 51.0 \\
Qwen3.6-35B-A3B & 48.7 & 59.0 \\
\bottomrule
\end{tabular}
\end{table}

\subsection{Sampling Density, Resolution, and Finding versus Linking}
\label{app:sampling}

\paragraph{Temporal coverage trades off against spatial detail.}
Table~\ref{tab:resolution_tradeoff} specifies the resolution and token
budgets behind Table~\ref{tab:sensitivity} and extends the sweep to 256
frames/video. The 720-pixel cap applies to the 32-frame protocol. At
64--256 frames/video, Qwen2.5-VL-7B uses lower resolutions to keep joint
visual input near 44.4K tokens/query. Tokens/frame are measured means after
image quantization across source aspect ratios, rather than a fixed token
count implied by the pre-resize cap.

\begin{table}[htbp]
\centering
\caption{Direct Qwen2.5-VL-7B: frame--resolution trade-off on all 2{,}000
queries. K denotes thousands of tokens.}
\label{tab:resolution_tradeoff}
\small
\begin{tabular}{rrrrr}
\toprule
Frames/video & Long-side cap & Tokens/frame & Visual tokens/query & Overall \\
\midrule
32 & 720 px & 374 & 37.1K & 26.7 \\
64 & 560 px & 224 & 44.4K & 28.5 \\
128 & 392 px & 112 & 44.4K & 29.2 \\
256 & 280 px & 56 & 44.4K & 29.8 \\
\bottomrule
\end{tabular}
\end{table}

At 256 frames/video, a 16:9 frame has a shorter side of approximately
158 pixels. TA, PDR, and ER improve to 27.0, 28.9, and 27.7, respectively
(+4.7, +6.4, and +4.2 points relative to 32 frames), while OCR decreases
from 39.3 to 34.3. Thus, a larger frame count alone does not describe the
information available to the model, and this sweep is not an intervention
on temporal sampling at fixed spatial resolution.

\paragraph{Dense and group-level source pools.}
Table~\ref{tab:dense_pool} evaluates Qwen3.6-35B-A3B under per-video,
per-group, and dense source pools. In the densest setting, sampling is
requested at 1 FPS but joint video input is capped at 224K tokens. The
realized mean is 612.7 unique source frames/query, or approximately one
frame per 15 seconds; this is not realized 1-FPS input.

\begin{table}[htbp]
\centering
\caption{Qwen3.6-35B-A3B on CLoVR-Bench with different source pools.
These are system comparisons; cumulative tokens and calls are not matched.}
\label{tab:dense_pool}
\small
\begin{tabular}{lrr}
\toprule
Source pool & Direct Overall & + HOLMES Overall \\
\midrule
32 frames/video & 48.7 & 59.0 \\
256 frames/group & 51.5 & 61.7 \\
1 FPS requested, 224K-token cap & 53.4 & 63.0 \\
\bottomrule
\end{tabular}
\end{table}

With the 32-frame/video pool, HOLMES uses 99.2 unique source frames,
61.8K cumulative visual tokens, and 14.2 calls/query. Dense direct
inference uses 612.7 frames, 219.6K visual tokens, and one call/query.
With the dense pool, HOLMES uses 231.5K cumulative visual tokens and
22.6 calls/query because crops and pair checks revisit evidence. Its 63.0
score therefore demonstrates a gain with a dense source pool, rather than
an advantage at identical compute.

\begin{table}[htbp]
\centering
\caption{Direct Qwen3.6-35B-A3B diagnostics by taxonomy level and evidence
sparsity under the source pools in Table~\ref{tab:dense_pool}.}
\label{tab:finding_linking}
\small
\setlength{\tabcolsep}{4pt}
\begin{tabular}{lrrrrrr}
\toprule
Source pool & L1 & L2 & L3 & Dense & Sparse & Needle-like \\
\midrule
32 frames/video & 58.2 & 47.2 & 41.5 & 60.8 & 48.1 & 37.2 \\
256 frames/group & 62.0 & 51.8 & 42.6 & 64.7 & 51.8 & 38.3 \\
1 FPS requested, 224K cap & 64.2 & 54.2 & 44.0 & 67.8 & 54.0 & 39.0 \\
\bottomrule
\end{tabular}
\end{table}

Relative to 32 frames/video, the densest direct input improves L1 and
Dense cases by 6.0 and 7.0 points, but L3 and Needle-like cases by only
2.5 and 1.8 points (Table~\ref{tab:finding_linking}). These results are
consistent with additional coverage helping localized perception and
finding more than higher-order integration. They do not isolate linking
from every other source of error: sparse evidence may still be missed.
Together with the visual-binding ablation, they indicate that increasing
temporal coverage does not by itself remove the cross-video reasoning
bottleneck.

\subsection{Resource Accounting and Practical Cost}
\label{app:resources}

\paragraph{Measurement protocol.}
The Qwen2.5-VL-7B resource measurements below cover all 2{,}000 queries on
one H100-80GB at batch size one, with resident model weights and indexed
video seeking. End-to-end latency includes video I/O, retries, and
controller work, and excludes one-time model loading. Calls, tokens, and
latency are means per query. Unique source frames/video is the total
number of distinct decoded source frames across queries divided by the
total number of source-video instances. Proposals are deduplicated, so an
external frame cap is an upper bound rather than a quota. Visual-token
counts are cumulative across all calls, including repeated views and
crops; revisiting a frame increases tokens but not unique source frames.
Tables~\ref{tab:resource_baselines} and~\ref{tab:module_cost} report
method-level and module-level consumption, respectively.

\begin{table}[htbp]
\centering
\caption{Realized resources for every method in Table~\ref{tab:holmes_main}
under a 32-source-frame/video ceiling. Tokens and calls are not matched.}
\label{tab:resource_baselines}
\small
\setlength{\tabcolsep}{4pt}
\begin{tabular}{lrrrrr}
\toprule
Method & Overall & Frames/video & Visual tokens/query & Calls/query & Seconds/query \\
\midrule
AKS & 30.4 & 32.0 & 37.1K & 1.0 & 19.8 \\
FOCUS & 31.7 & 32.0 & 37.1K & 1.0 & 21.6 \\
Q-Frame & 33.0 & 32.0 & 37.1K & 1.0 & 23.9 \\
VideoAgent & 34.5 & 31.8 & 42.6K & 8.0 & 52.7 \\
LVAgent & 36.4 & 31.6 & 46.8K & 10.9 & 68.4 \\
HOLMES & 41.0 & 31.4 & 52.3K & 13.6 & 82.1 \\
\bottomrule
\end{tabular}
\end{table}

\begin{table}[htbp]
\centering
\caption{HOLMES module-level resource use per query with Qwen2.5-VL-7B
and the 32-source-frame/video external cap.}
\label{tab:module_cost}
\small
\setlength{\tabcolsep}{5pt}
\begin{tabular}{lrrrr}
\toprule
Component & Calls & Visual tokens & Text tokens in/out & Seconds \\
\midrule
Detective & 2.1 & 0 & 3.0K / 0.8K & 5.7 \\
Observer & 6.4 & 37.8K & 6.2K / 1.0K & 38.9 \\
Cross-Examiner & 4.1 & 14.5K & 7.0K / 0.8K & 31.5 \\
Tribunal & 1.0 & 0 & 1.7K / 0.2K & 3.2 \\
Decode/seek/controller & 0 & 0 & 0 / 0 & 2.8 \\
\midrule
Total & 13.6 & 52.3K & 17.9K / 2.8K & 82.1 \\
\bottomrule
\end{tabular}
\end{table}

The Observer and Cross-Examiner account for 85.7\% of latency. The Observer
inspects 97.3 unique source frames/query plus 7.6 local crops
(184 visual tokens/crop). After typed blocking, the Cross-Examiner performs
18.4 visual pair checks/query, packing a mean of 4.5 pairs/call into
4.1 calls/query.

\paragraph{Captioning control.}
Caption-then-Fuse uses the same backbone to caption each video independently
(at most 192 generated tokens/video), followed by one text-only fusion
call. Table~\ref{tab:caption_cost} shows that denser captioning explains
part of the gap to agent baselines. HOLMES remains 4.1 points above the
128-frame captioning control while using approximately 45\% fewer visual
tokens, but 1.15 times its latency and more calls.

\begin{table}[htbp]
\centering
\caption{Captioning controls and HOLMES on CLoVR-Bench with Qwen2.5-VL-7B.
HOLMES uses adaptive source selection within the stated external cap.}
\label{tab:caption_cost}
\small
\setlength{\tabcolsep}{4pt}
\begin{tabular}{lrrrrr}
\toprule
System & Frames/video & Overall & Calls/query & Visual tokens/query & Seconds/query \\
\midrule
Caption-then-Fuse & 32 & 32.7 & 4.1 & 37.1K & 43.8 \\
Caption-then-Fuse & 128 & 36.9 & 4.1 & 95.7K & 71.6 \\
HOLMES & $\leq 32$ & 41.0 & 13.6 & 52.3K & 82.1 \\
\bottomrule
\end{tabular}
\end{table}

\subsection{Comparisons under Common Resource Ceilings}
\label{app:matched_budgets}

To separate framework gains from additional resource use, we rerun the
three agent methods on Qwen2.5-VL-7B with at most 32 unique source
frames/video and 40K cumulative visual tokens/query, varying the call
ceiling (Table~\ref{tab:matched_calls}). HOLMES exceeds LVAgent by 3.5
points at eight calls. These are common maxima, not identical realized
token or call counts.

\begin{table}[htbp]
\centering
\caption{CLoVR-Bench Overall under common source-frame, visual-token,
and call ceilings. All rows use at most 32 unique source frames/video
and 40K cumulative visual tokens/query.}
\label{tab:matched_calls}
\small
\begin{tabular}{rrrr}
\toprule
Maximum calls/query & VideoAgent & LVAgent & HOLMES \\
\midrule
4 & 33.1 & 33.7 & 35.8 \\
8 & 34.2 & 35.3 & 38.8 \\
12 & 34.4 & 36.1 & 40.6 \\
\bottomrule
\end{tabular}
\end{table}

At 12 calls/query, the call ceiling does not bind the two baselines.
The 40K visual-token cap clips 4.8\%, 11.6\%, and 37.9\% of queries
for VideoAgent, LVAgent, and HOLMES, respectively, mainly reducing
Cross-Examiner pair checks for HOLMES.

\paragraph{Controlled benchmark difficulty.}
Table~\ref{tab:benchmark_difficulty} applies the same Qwen2.5-VL-7B
backbone and common ceilings to MVU-Eval and CLoVR-Bench. The bare model
drops 16.4 points on CLoVR-Bench, and all four structured systems drop
12.0--13.0 points. The harder regime is therefore observed across methods.
This contrast does not isolate video duration causally: the benchmarks
also differ in their tasks and evidence distributions.

\begin{table}[htbp]
\centering
\caption{Cross-benchmark comparison under ceilings of 32 unique source
frames/video, 40K cumulative visual tokens/query, and eight calls/query.
The last column is CLoVR-Bench minus MVU-Eval, in percentage points.}
\label{tab:benchmark_difficulty}
\small
\begin{tabular}{lrrr}
\toprule
Method & MVU-Eval & CLoVR-Bench & Difference \\
\midrule
Bare model & 43.1 & 26.7 & $-16.4$ \\
Caption-then-Fuse & 44.7 & 32.7 & $-12.0$ \\
VideoAgent & 46.6 & 34.2 & $-12.4$ \\
LVAgent & 47.3 & 35.3 & $-12.0$ \\
HOLMES & 51.8 & 38.8 & $-13.0$ \\
\bottomrule
\end{tabular}
\end{table}

\subsection{Budget-Controlled Generalization}
\label{app:generalization}

Table~\ref{tab:controlled_transfer} compares the bare model, captioning,
and agent methods using Qwen2.5-VL-7B on LongVideoBench validation
($N=1{,}337$), MLVU development multiple-choice tasks ($N=2{,}175$), and
MVU-Eval ($N=1{,}824$). Every method is limited to 32 unique source
frames \emph{per query}, 20K cumulative visual tokens/query, and eight
calls/query. These ceilings are stricter than the \emph{per-video}
32-frame and 40K-token ceilings in
Table~\ref{tab:benchmark_difficulty}; the two sets of MVU-Eval scores
must not be mixed.

\begin{table}[htbp]
\centering
\caption{Transfer under common ceilings of 32 unique source frames/query,
20K visual tokens/query, and eight calls/query. LongVideoBench uses
validation accuracy and MLVU uses M-Avg over seven multiple-choice tasks.}
\label{tab:controlled_transfer}
\small
\begin{tabular}{lrrr}
\toprule
Method & LongVideoBench & MLVU & MVU-Eval \\
\midrule
Bare model & 54.7 & 70.2 & 42.8 \\
Caption-then-Fuse & 56.0 & 70.9 & 44.1 \\
VideoAgent & 56.8 & 71.3 & 46.3 \\
LVAgent & 57.2 & 71.7 & 47.0 \\
HOLMES & 57.9 & 72.1 & 51.4 \\
\bottomrule
\end{tabular}
\end{table}

The HOLMES--LVAgent confidence intervals on LongVideoBench and MLVU are
$[-0.6,2.1]$ and $[-0.4,1.2]$ points, respectively. Both include zero,
so these controls do not establish a significant advantage on single-video
benchmarks. On multi-video MVU-Eval, the 4.4-point improvement has a
95\% confidence interval of $[2.2,6.5]$ with $p<0.001$, using a
10{,}000-resample paired multiway-cluster bootstrap over source groups
and video IDs to account for shared sources. The capped LongVideoBench
and MLVU scores (57.9 and 72.1) are lower than the original, resource-unmatched
HOLMES results (58.4 and 72.5) in Table~\ref{tab:holmes_generalization}.

\subsection{Scaling with Video Count and Duration}
\label{app:scaling}

Let $V$ be the number of videos, $B_f$ the external source-frame cap per
video, $C$ the number of fact cards, $T$ the number of rounds, and $K$
the cap on binding comparisons per round. With fixed controller caps,
Observer source-frame acquisition scales as $O(VB_f)$; at fixed sampling
rate without that frame cap, it grows with total video duration. Naive
candidate pair construction is $O(C^2)$, while typed blocking prunes
candidates and expensive visual verification is bounded by $O(TK)$ pair
checks. These bounds count evidence inspections, not exact Transformer
FLOPs, and do not imply unconditional linear runtime.

\begin{table}[htbp]
\centering
\caption{Measured HOLMES scaling with Qwen2.5-VL-7B under the
32-source-frame/video external cap. Duration bins contain exactly three
videos/query and 100 task- and sparsity-stratified queries each.}
\label{tab:scaling}
\small
\begin{tabular}{lrrrr}
\toprule
Setting & Queries & Calls/query & Visual tokens/query & Seconds/query \\
\midrule
\multicolumn{5}{l}{\textit{Number of videos per query}} \\
2 & 800 & 11.1 & 34.3K & 58.0 \\
3--4 & 950 & 14.4 & 57.3K & 87.0 \\
5--6 & 250 & 18.8 & 90.9K & 140.0 \\
\midrule
\multicolumn{5}{l}{\textit{Duration per video, with three videos per query}} \\
30--45 minutes & 100 & 12.8 & 49.7K & 75.4 \\
45--60 minutes & 100 & 13.4 & 51.6K & 82.3 \\
60+ minutes & 100 & 14.1 & 53.9K & 90.8 \\
\bottomrule
\end{tabular}
\end{table}

Table~\ref{tab:scaling} shows increasing cost with video count and a
smaller increase with duration when source frames are capped. The
per-video cap limits visual exposure even as longer inputs incur
additional search and control work. Neither this measurement nor the
bounded pair-verification policy removes the quadratic worst case of
candidate construction.

\subsection{Robustness to Retrieval and Binding Errors}
\label{app:robustness}

We perturb HOLMES with Qwen2.5-VL-7B under the 32-source-frame/video
external cap using five fixed seeds, stratifying sampled perturbations
by task and evidence sparsity. For retrieval, the eligible set consists
of fact cards overlapping at least one gold support interval; the
specified fraction is removed after round-one Observer output. For
binding, eligible audited decisions agree with the gold links; sampled
positive and negative decisions are flipped proportionally after
round-one Cross-Examiner output. Rounds two and three may relocalize
evidence or revoke corrupted bindings. Global-semantic support without
a gold interval is not part of the retrieval-drop denominator.
Table~\ref{tab:robustness} reports the resulting accuracy.

\begin{table}[htbp]
\centering
\caption{Overall accuracy under injected upstream errors. Entries are
mean $\pm$ standard deviation over five perturbation seeds; variation
reflects the sampled corruption, not independent model training runs.}
\label{tab:robustness}
\small
\setlength{\tabcolsep}{5pt}
\begin{tabular}{lcccc}
\toprule
Injected error & 0\% & 10\% & 20\% & 30\% \\
\midrule
Retrieval-card drops & $41.0\pm0.00$ & $40.1\pm0.18$ & $38.4\pm0.27$ & $36.6\pm0.35$ \\
Binding-decision flips & $41.0\pm0.00$ & $39.6\pm0.22$ & $37.5\pm0.31$ & $35.1\pm0.44$ \\
\bottomrule
\end{tabular}
\end{table}

At 20\% retrieval noise, disabling targeted refinement reduces accuracy
from $38.4\pm0.27$ to $35.5\pm0.32$, a 2.9-point difference. At 20\%
binding noise, bypassing constraint audits, revocation, and hard gates
reduces accuracy from $37.5\pm0.31$ to $31.7\pm0.48$, a 5.8-point
difference. Binding corruption is more damaging than retrieval-card
drops at the tested rates, and the recovery mechanisms only partly repair
the damage. These interventions diagnose sensitivity to specified errors;
they do not estimate the natural prevalence of retrieval or binding
failures. The result complements the summary-only-linking ablation in
Figure~\ref{fig:ablation_error} and makes the dependence on reliable
upstream evidence explicit.

\clearpage

\end{document}